\pdfoutput=1
\documentclass[11pt]{article}
\def\preprintbuild{}
\newcommand{\codenote}{\footnote{Code:
\url{https://github.com/R0k1e/perdura-agent}.}}
\newcommand{\paperauthors}{%
 \textbf{Haoyu Wang\textsuperscript{1,*}},
 \textbf{Zhen Wang\textsuperscript{2,*}},
 \textbf{Zhiyu Yang\textsuperscript{3}},
 \textbf{Hanqing Wang\textsuperscript{4}}, \\
 \textbf{Kaichen Huang\textsuperscript{1}},
 \textbf{Shuo Wang\textsuperscript{5,\dag}},
 \textbf{Bo An\textsuperscript{1,\dag}}
\\
 \textsuperscript{1}Nanyang Technological University\quad
 \textsuperscript{2}Nanjing University\quad
 \textsuperscript{3}University of Texas at Dallas
\\
 \textsuperscript{4}Shanghai University of Finance and Economics\quad
 \textsuperscript{5}Tsinghua University
}
\ifdefined\preprintbuild\else\documentclass[11pt]{article}\fi

\ifdefined\preprintbuild
  \usepackage[preprint]{acl}
\else
  \usepackage[review]{acl}
\fi

\usepackage{times}
\usepackage{latexsym}
\usepackage[T1]{fontenc}
\usepackage[utf8]{inputenc}
\usepackage{microtype}
\usepackage{inconsolata}
\usepackage{graphicx}
\usepackage{amsmath,amssymb}
\usepackage{booktabs,array,multirow}
\usepackage{xcolor}
\usepackage{listings}
\usepackage{enumitem}
\usepackage{algorithm}
\usepackage{algpseudocode}

\graphicspath{{../}}

\lstdefinestyle{casecode}{language=Python, basicstyle=\ttfamily\scriptsize,
  keywordstyle=\color{blue!65!black}\bfseries, commentstyle=\color{black!50}\itshape,
  stringstyle=\color{green!40!black}, morekeywords={await}, showstringspaces=false,
  columns=fullflexible, keepspaces=true, aboveskip=2pt, belowskip=2pt,
  breaklines=true}

\newcommand{\bench}[1]{\textsc{#1}}
\newcommand{\cs}[1]{\texttt{#1}}
\newcommand{\best}[1]{\textbf{#1}}
\newcommand{\second}[1]{\underline{#1}}
\newcommand{\sd}[1]{{\scriptsize$\pm$#1}}

\providecommand{\codenote}{}

\title{Perdura: The Model Decides, the Runtime Keeps State}

\providecommand{\paperauthors}{Anonymous ACL submission}
\author{\paperauthors}

\begin{document}
\maketitle
\ifdefined\preprintbuild
\begingroup\renewcommand\thefootnote{}\footnotetext{\textsuperscript{*}Equal
contribution.\quad\textsuperscript{\dag}Corresponding authors.}\endgroup
\fi

\begin{abstract}
Language-model agents work inside a harness, the loop that builds the
model's context and executes its actions. As models grow stronger, how much
should the harness still do? Today it keeps a transcript, a record of what
happened, and leaves the model to work out at every step what holds now. We
argue for a division of labor: the model decides, and the harness keeps the
state of the task. The division holds for any task when actions are code, as in
CodeAct: the state they create is the state of a running program.
\textbf{Perdura}\codenote{} is a CodeAct harness whose runtime keeps this
state and shows the model a projection of it. Against four widely used
harnesses, Perdura lies on the score--cost Pareto frontier in seven of
eight model--benchmark settings. Without its state mechanisms, a strong model holds its score within run-to-run variation at 11--38\% higher cost,
and a runtime killed mid-task resumes from its stored state.
\end{abstract}

\section{Introduction}
\label{sec:intro}

\begin{figure}[t]
\centering
\includegraphics[width=\columnwidth]{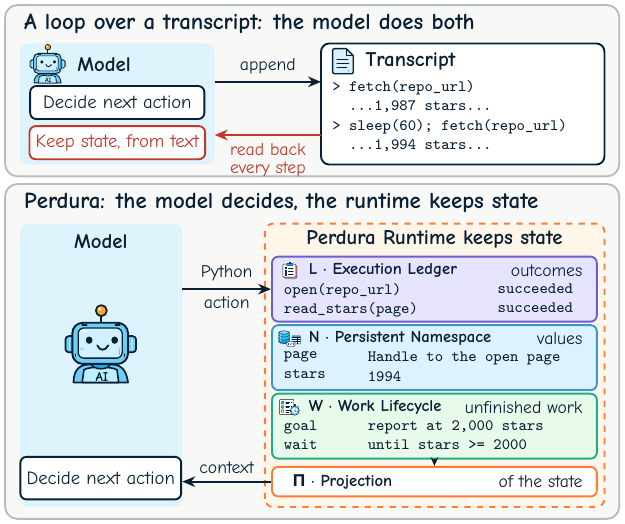}
\caption{\textbf{The model decides; the runtime keeps state.} One task at one moment: report when a repository reaches 2,000 stars. In a loop over a transcript, the state is text that the model reads back at every step. Perdura's runtime keeps it as an execution ledger ($L$) of calls, with the namespace ($N$) and work lifecycle ($W$) on it, and shows the model a projection ($\Pi$).}
\label{fig:labor}
\end{figure}

Agents built on language models now carry out work over many steps: they
write and run code, operate tools and wait on the world. They do so inside a
\emph{harness}, the system whose core loop builds the model's context,
executes its actions and feeds the results back \citep{claudecode}. As
models grow stronger, how much should the harness still do? Recent work answers that it should decide less, down to what stays in the
model's context \citep{shao2026clm,zeng2026freehand}. We agree that
decisions belong to the model. But deciding less is not doing less: the
state of the task must also be kept, and keeping it is not a decision.

We describe what today's harnesses share as a loop over a \emph{transcript}: each action and its
result are appended as text, and the next context is built from that text
(Figure~\ref{fig:labor}). A transcript records what happened; the
state of a task is what holds now: the outcomes of its calls, the
values it has computed and the work it has left unfinished. The loop cannot
act on the text it keeps, which is of use only to a reader, so the model
works the state out again at every step. Take an agent that must report when a repository reaches 2,000
stars. The transcript holds the page it fetched, as HTML or a screenshot,
but not as a variable: the model reads the count out
of the text again, or saves it to a file and loads it back. Nothing says
when to look again or, if the harness process dies as the report is sent, whether it
arrived. A strong model can keep state this way, re-reading, recomputing and
polling, at a cost in model calls and context, and what only the harness process held dies with that process.

We argue for a division of labor: \textbf{the model decides, and the runtime
keeps state}, where the runtime is the part of the harness that executes the
model's actions. 
\emph{Deciding} what to do next takes judgment, which is what a language
model is for. \emph{Keeping state} takes none: it is deterministic, and asks only that nothing be lost or invented. Judgment adds nothing to such work, and a model that does it pays for it in tokens at every step.

The division has been argued within a single domain, where the state the
harness keeps is designed by hand for the task \citep{jiang2026harness1}.
Code makes it general. When every action is a piece of code, as in CodeAct
\citep{codeact}, the state it creates is the state of a running program:
no one has to define it for the task, the model uses it as any program uses its state, by
name, and every call and every wait passes through the runtime as it
happens. Running the model's code is not enough, though: a harness can run
it as one more tool and keep only a transcript of what it printed, leaving
the model to save state with code of its own.

A runtime that holds this state can keep each kind
under a fixed guarantee, modelled on a mature discipline: databases for the
outcomes of calls, interpreters for values, and operating systems for
unfinished work. Prior agent systems keep part of this state: a program's values
across turns \citep{taskweaver,ran2026caveagent}, or waits and recovery
beneath agent code \citep{zhang2026agentlibos}. Kept apart, the parts have
no common point to restore from; Perdura keeps all on one ledger.

\begin{figure*}[t]
\centering
\includegraphics[width=\linewidth]{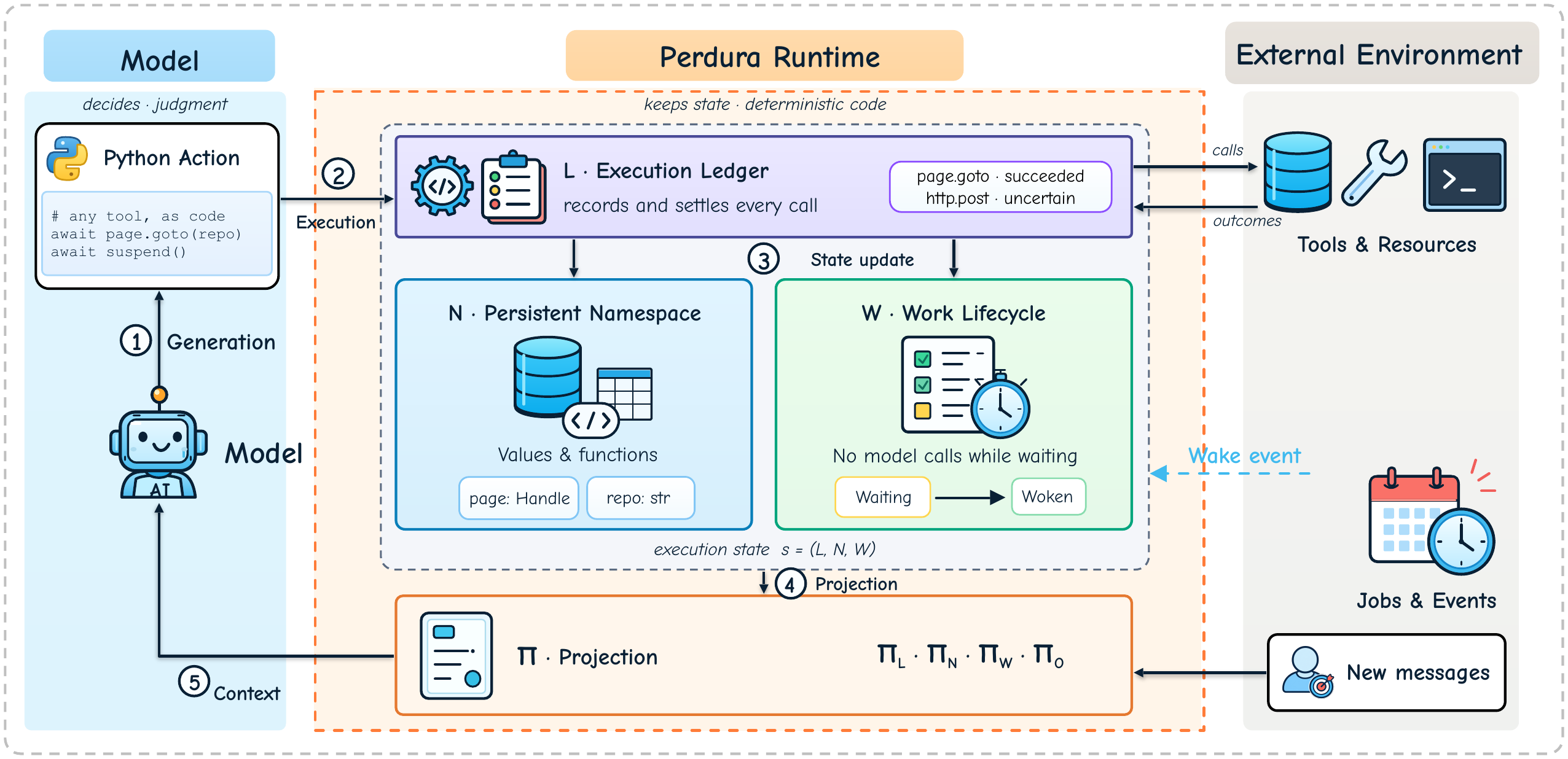}
\caption{\textbf{The runtime keeps one state and shows the model its projection.} The model proposes an executable
Python action from its context. The runtime runs it, the execution ledger ($L$) settles each call it makes, and on that record the step updates the
persistent namespace ($N$) and the work lifecycle ($W$). The three form one
state, restored together. The projection $\Pi$ builds the next
context from this state.}
\label{fig:runtime}
\end{figure*}

\textbf{Perdura} is a CodeAct harness built on this division
(Figure~\ref{fig:runtime}). Its base is an \emph{execution ledger} ($L$), which records every call the code makes and whether its
effect is established. On this record the runtime keeps what the code
produces: values and live resources in a \emph{persistent namespace} ($N$),
and unfinished work in a \emph{work lifecycle} ($W$). The three are one
state, saved and restored together, and at each step the model sees a
\emph{projection} ($\Pi$) of it, which takes the place of the transcript.

Our contributions are:

\begin{itemize}[leftmargin=*,itemsep=1pt,topsep=3pt]
\item \textbf{Program state as the state of the task.} We argue that under CodeAct the state that actions create is the state of a program, so the runtime can keep it for any task, without a state format written for that task (\S\ref{sec:state}).
\item \textbf{Perdura.} We build a CodeAct harness whose runtime keeps
this state as an execution ledger with a persistent namespace and a work
lifecycle on it, shows the model a projection of it, and restores it after
interruption (\S\ref{sec:method}).
\item \textbf{Evidence.} Perdura lies on the score--cost Pareto frontier in
seven of eight settings; without the namespace, the work lifecycle or the projection a strong model keeps its score within run-to-run variation at a higher cost; and the ledger's guarantees hold under fault injection (\S\ref{sec:evaluation}).
\end{itemize}

\section{The State of a Task and Its Guarantees}
\label{sec:state}

The division rests on what the state is and on what keeping it must guarantee.

\paragraph{Agent loop.}
An agent pursues an objective $u_0$. At step $t$ a harness gives the model a
context $c_t$, the model chooses an action $a_t$, and executing $a_t$ yields
an observation $o_{t+1}$. The interaction history is
$h_t=(u_0,o_0,a_0,\ldots,o_t)$. We consider tasks in which $a_t$
depends on earlier steps, not only on $o_t$.

\paragraph{The state of a task.}
Later actions depend on what earlier ones produced; we call this the
\emph{state of the task} $s_t$. Its base is the record of \emph{outcomes}: what earlier calls did to the world, and whether each effect took
hold. On it rest the two kinds of content that the agent's code produces.
\emph{Values} are its computed values and live resources, such as a browser page. \emph{Unfinished work} is a commitment whose completion
depends on a future event. None of this involves a choice: given the actions
taken and what they returned, $s_t$ is determined; only $a_t$ is chosen.

\paragraph{Keeping state through the model.}
We model today's harnesses as \emph{transcript-based}: such a harness stores only the history and sets $c_t=f(h_t)$,
where $f$ appends, truncates or summarizes. $h_t$ records what happened, not what holds now, and the harness cannot act on it, so the model recovers
$s_t$ from text at every step (Appendix~\ref{app:problem}): it queries again or retries a call whose reply never came, recomputes or reloads a value that survives only as printed text, and polls for a commitment that nothing says when to resume. A strong model can carry this burden, at a cost in context and needless actions; what only the harness process held is lost with it.

\paragraph{Keeping state in the runtime.}
The alternative is for the runtime to maintain $s_t$ and to derive the context from it:
\begin{equation}
s_{t+1}=\delta(s_t,a_t,o_{t+1}),\qquad c_t=\Pi(s_t,o_t),
\label{eq:division}
\end{equation}
where the model contributes only $a_t$, and $\delta$ and $\Pi$ belong to the
runtime. The runtime can maintain $s_t$ when $a_t$ is code, as in CodeAct: $s_t$ is then the state of the program it executes, the calls made, the values bound and the waits registered, each of which passes through the runtime as the code runs.   For each
kind of state, $\delta$ owes a guarantee, modelled on the discipline that already keeps that kind of state, and one more for the state as a whole:
\begin{itemize}[leftmargin=*,itemsep=0pt,topsep=2pt]
\item \textbf{Outcomes}, as in a database: the request of a call is recorded
before it runs; its outcome is settled, as uncertain when it cannot be known, and the runtime never retries it.
\item \textbf{Values}, as in an interpreter: serializable values bound by completed steps stay
available to later code, across steps and loss of the runtime process; a live resource keeps its identity while the runtime lives.
\item \textbf{Unfinished work}, as in an operating system: commitments and their wait conditions
are explicit, and the agent suspends and is woken without polling.
\item \textbf{Recovery}: the state is saved and restored
as one, and no completed step is replayed. Replay is ruled out because the effects already made on the world cannot be rolled back.
\end{itemize}

\section{Perdura}
\label{sec:method}

Perdura realizes the division of \S\ref{sec:state}: the model writes the next program, and the runtime keeps the state of the task under the four guarantees.

\subsection{Overview}
\label{sec:method_arch}

In Perdura the state of the task is
\begin{equation}
s_t=(L_t,N_t,W_t),
\label{eq:runtime_state}
\end{equation}
where the execution ledger $L$ is the base, the record of every call and its outcome, and the namespace $N$ and the work
lifecycle $W$ are the content kept on it. The \emph{runtime} holds and advances it in one \emph{runtime process}; the agent's code runs in a \emph{sandbox process}, which can be replaced between steps.

Each model invocation and the code it selects form one \emph{step}, which passes through the five points numbered in Figure~\ref{fig:runtime}. (1)~\emph{Generation}:
from its context the model returns a short statement of intent and a
program. (2)~\emph{Execution}: the runtime validates the program and runs it in the sandbox; every call the code makes goes through the ledger, which
records it before it runs and settles its outcome. (3)~\emph{State update}:
the step's record is committed together with the new versions of $N$ and
$W$, which is $\delta$ of Eq.~\ref{eq:division}. (4)~\emph{Projection}: the
runtime builds the next context from the state and the current observation, and (5)~the model receives this \emph{context} as the input of its next step, which starts again at (1).

We follow one task: \emph{report when a repository
reaches 2,000 stars}. The agent opens the page, waits on the star
count and reports when it resolves; Appendix~\ref{app:cases} follows recorded runs.

\subsection{Execution ledger ($L$)}
\label{sec:method_ledger}

The ledger is a record that the runtime can act on, as it cannot on a transcript: every call passes through it as a typed entry with a settled outcome. Each call becomes an \emph{Operation} that holds its exact request, its phase, which is committed, executing or settled, and its outcome, which is succeeded, failed or \emph{uncertain}. An Operation whose
reply was never received is uncertain; the runtime never re-runs it, and
whether to verify or retry is the agent's decision. Opening the repository
page in our task is one Operation, settled as succeeded.

\begin{table*}[t]
\centering
\small
\setlength{\tabcolsep}{3.8pt}
\begin{tabular}{@{}ll rrrr @{\hspace{14pt}} rrrr@{}}
\toprule
 & & \multicolumn{4}{c}{\textbf{GPT-5.6 Terra}} & \multicolumn{4}{c}{\textbf{GLM-5.3 Flash}} \\
\cmidrule(lr){3-6}\cmidrule(l){7-10}
\textbf{Benchmark} & \textbf{Harness} & Score & Cost (\$) & Calls & Time (h) & Score & Cost (\$) & Calls & Time (h) \\
\midrule
\multirow{5}{*}{\bench{WildClaw}}
 & Claude Code & 63.60\sd{5.15} & 17.03 & 1,158 & 5.9 & 47.21\sd{2.51} & 2.52 & 1,676 & \second{7.8} \\
 & Codex       & \second{66.74}\sd{2.43} & \second{13.57} & 985 & \second{5.6} & 43.86\sd{2.31} & 3.91 & 2,076 & 8.7 \\
 & Hermes      & \best{67.11}\sd{2.77} & 16.12 & 884 & 7.1 & 51.26\sd{3.07} & \second{1.93} & 1,783 & 8.4 \\
 & OpenClaw    & 62.06\sd{1.11} & 25.60 & 1,413 & 5.8 & \second{53.78}\sd{1.98} & 4.30 & 2,679 & 8.6 \\
 & \textbf{Perdura} & 63.98\sd{0.74} & \best{11.33} & 756 & \best{4.6} & \best{55.34}\sd{1.30} & \best{1.65} & 1,504 & \best{6.2} \\
\midrule
\multirow{5}{*}{\bench{ToolMaze}}
 & Claude Code & 32.25\sd{1.75} & \best{20.10} & 2,186 & \best{4.4} & 37.50\sd{1.50} & 1.67 & 2,505 & \second{7.4} \\
 & Codex       & 29.25\sd{2.60} & 24.87 & 2,769 & 5.4 & 31.75\sd{4.51} & \best{1.37} & 3,022 & 12.0 \\
 & Hermes      & \second{43.50}\sd{2.50} & \second{21.46} & 2,633 & 5.0 & \second{41.08}\sd{1.13} & 1.69 & 3,005 & \best{4.6} \\
 & OpenClaw    & 24.75\sd{2.41} & 33.11 & 1,795 & \second{4.5} & 37.83\sd{1.01} & 2.77 & 2,298 & 7.6 \\
 & \textbf{Perdura} & \best{44.00}\sd{1.00} & 21.70 & 2,763 & 9.3 & \best{49.17}\sd{1.42} & \second{1.62} & 3,033 & 7.8 \\
\midrule
\multirow{5}{*}{\bench{BEAM}}
 & Claude Code & 34.15\sd{1.16} & 44.56 & 2,582 & 6.3 & \best{49.29}\sd{1.50} & \second{3.27} & 1,664 & 6.0 \\
 & Codex       & 30.25\sd{0.95} & \best{10.45} & 1,100 & \best{2.7} & 34.43\sd{0.57} & 3.63 & 2,964 & \second{4.0} \\
 & Hermes      & 31.62\sd{1.24} & 34.70 & 2,142 & \second{3.6} & 39.22\sd{0.78} & \best{2.19} & 2,459 & \best{4.0} \\
 & OpenClaw    & \second{38.32}\sd{0.13} & 38.01 & 2,064 & 6.7 & 47.05\sd{3.99} & 3.77 & 1,560 & 8.6 \\
 & \textbf{Perdura} & \best{39.73}\sd{1.60} & \second{14.62} & 1,779 & 5.1 & \second{48.73}\sd{1.25} & 3.63 & 3,054 & 7.3 \\
\midrule
\multirow{5}{*}{\bench{SentinelBench}}
 & Claude Code & \second{80.00}\sd{7.00} & 40.39 & 3,410 & 20.2 & \second{67.00}\sd{2.65} & 3.91 & 2,939 & 20.2 \\
 & Codex       & \best{82.33}\sd{4.04} & 28.87 & 3,203 & \second{12.1} & 41.33\sd{2.08} & 3.92 & 5,117 & 16.1 \\
 & Hermes      & 70.33\sd{5.51} & \best{15.54} & 1,563 & 13.8 & 60.67\sd{4.62} & \best{1.41} & 2,096 & 15.7 \\
 & OpenClaw    & 67.67\sd{2.08} & 45.19 & 4,085 & 12.9 & \best{67.33}\sd{6.51} & 5.74 & 4,049 & \best{12.3} \\
 & \textbf{Perdura} & 76.33\sd{3.21} & \second{17.26} & 1,825 & \best{11.3} & 65.33\sd{8.02} & \second{2.41} & 2,886 & \second{13.0} \\
\bottomrule
\end{tabular}
\caption{\textbf{Perdura has the best score in four of eight settings and one
of the two lowest costs in six.} Means of three runs; scores carry the standard deviation over runs, and Calls are model calls. In each setting,
\textbf{bold} marks the best and \underline{underline} the second-best score,
cost and time. Token counts and cache rates are in
Appendix~\ref{app:full_tables}.}
\label{tab:main_results}
\end{table*}

\subsection{Persistent namespace ($N$)}
\label{sec:method_namespace}

Perdura keeps the state produced by the agent's code in a persistent
namespace of values, functions and Handles. Each step saves serializable values and functions as a namespace version that a later runtime process can restore. The namespace is not rolled back: a step that fails partway
keeps the bindings it made, because the effects of that code have already
occurred and a rollback would open a gap between the namespace and the
world.

Some state cannot be a value: a browser page, a tool-server connection, a
shell session, or the result of a call that has not yet returned. Perdura
represents it as a \emph{Handle}, a reference to a live resource or a runtime object. The
resource itself is held by the runtime and $N_t$ holds only the Handle, so
its identity survives steps and replacement of the sandbox process; the repository page in our task is one. If the runtime
is lost, the Handle reports the resource gone. A Handle is also a callback channel: a long-running
call returns one immediately, and when its result or a registered condition
arrives, the runtime delivers a readiness message, which wakes the agent if it is suspended.

\subsection{Work lifecycle ($W$)}
\label{sec:method_work}

Perdura makes each commitment an explicit \emph{WorkItem} with a goal, a
completion condition, a phase and an optional wait. The objective the user
gave is the outermost commitment, and WorkItems are the commitments the agent
opens under it. A WorkItem moves from ready to active to completed, or is
cancelled, and the runtime does not let the agent finish while one is open.

Waiting costs no model call. A commitment, the objective included, can register a wait on a message, a Handle event or a deadline, and the agent then suspends. The runtime follows the actor model \citep{agha1986actors}: each agent takes one message at a time from a mailbox, where the events it waits on and the messages sent to it arrive. Between steps the runtime holds the live resources behind Handles and wakes the agent when such a message arrives. In our task the agent registers the star-count predicate on
the page Handle and suspends; the model is next called when the count reaches 2,000.

\subsection{Projection ($\Pi$)}
\label{sec:method_projection}

The runtime builds each context from the state:
\begin{equation}
\begin{split}
c_t=\Pi(s_t,o_t)=\big[&\Pi_L(L_t),\Pi_N(N_t),\\
&\Pi_W(W_t),\Pi_O(o_t)\big].
\end{split}
\label{eq:projection}
\end{equation}
It has a component for each part of the state: $\Pi_L$ shows the latest steps as the ledger recorded them and the settled outcomes of earlier calls; $\Pi_N$
lists variables by name, type and a short excerpt, while full values stay
available to code; $\Pi_W$ shows the objective and the open work under it,
with what each item waits on; and $\Pi_O$ carries the current observation and
new messages. Older steps are represented by the state they left in $N$ and $W$, and stay searchable in the ledger. $\Pi$ presents the state; what to do with it is the model's decision.

\subsection{One state, one restore point}
\label{sec:method_consistency}

The ledger is what makes $L$, $N$ and $W$ one state. A namespace version is committed
with the record of the step that produced it, and a WorkItem and its wait
are records in the ledger, so a position in the ledger fixes all
three. Kept as separate stores they would have no common restore point: a
namespace checkpoint without the ledger can repeat an effect that already
completed, and a ledger without the namespace loses the values it produced.
Because the ledger says which steps completed and which calls were in
flight, the namespace is restored without replaying any completed step.

\paragraph{Fault model.}
We consider the loss of the runtime process at any point, including while an
external call is in flight, so that a call may have taken effect without its
reply being received. Perdura keeps the guarantees of \S\ref{sec:state}
under this model through the order of its writes: a call's request is
committed before it runs and its outcome only once it is known, and a step's
record and namespace version are committed together, so a restart can tell a
finished step or call from an interrupted one
(Appendix~\ref{app:implementation}). External effects are not reversed; an
interrupted call is settled as uncertain. If the runtime dies after our
report is submitted and before its reply arrives, the restarted agent finds
the report's Operation settled as uncertain, not missing.

\section{Evaluation}
\label{sec:evaluation}

We test the division in three parts.
The end-to-end comparison tests whether a harness that keeps state reaches the frontier of four widely used harnesses (\S\ref{sec:eval_rq1}), withdrawing one mechanism at a time shows what the model pays to keep that state itself (\S\ref{sec:eval_rq2}), and killing the runtime mid-task tests the ledger's guarantees (\S\ref{sec:eval_rq3}).

\subsection{Setup}
\label{sec:eval_setup}

\paragraph{Benchmarks.}
We use four benchmarks with complementary demands
(Appendix~\ref{app:protocol}): \bench{WildClaw}~\citep{wildclawbench}, 60 human-authored tasks run with real shells, browsers and file systems;
\bench{ToolMaze}~\citep{toolmaze}, 400 multi-tool orchestration cases with
injected tool failures; \bench{BEAM}~\citep{beam}, 400 long-term memory
questions over conversations of 128K to 10M tokens; and
\bench{SentinelBench}~\citep{sentinelbench}, 100 asynchronous browser
monitoring tasks. \bench{WildClaw} is a general scenario; the other three each stress one part of the state: \bench{ToolMaze} chains tool results, which $N$
keeps; \bench{SentinelBench} waits on external events, which $W$ handles;
and \bench{BEAM} needs facts from a conversation too long to reread, which
the agent keeps in $N$ and sees through $\Pi$ at each step.

\paragraph{Harnesses and models.}
We compare Perdura with four widely used harnesses: Claude
Code~\citep{claudecode}, Codex~\citep{codexcli},
Hermes~\citep{hermesagent} and OpenClaw~\citep{openclaw}. Every harness is
run on two base models, GPT-5.6 Terra~\citep{gpt56terra} and GLM-5.3
Flash~\citep{glm53flash}, called Terra and GLM below, in isolated containers with the same benchmark
instructions, permissions, tools and time limits; every harness runs with its default configuration; Appendices~\ref{app:protocol} and~\ref{app:openclaw_embedding} give the details.

\paragraph{Measurement.}
Every cell is the mean of three independent runs, 28,800 task executions in all; we report the standard
deviation over runs. Calls, tokens, time and cost count each task's final
attempt, excluding attempts lost to the infrastructure. Cost bills cached input tokens at the cached rate; Appendix~\ref{app:efficiency} lists the prices we use.

\begin{figure*}[t]
\centering
\includegraphics[width=\linewidth]{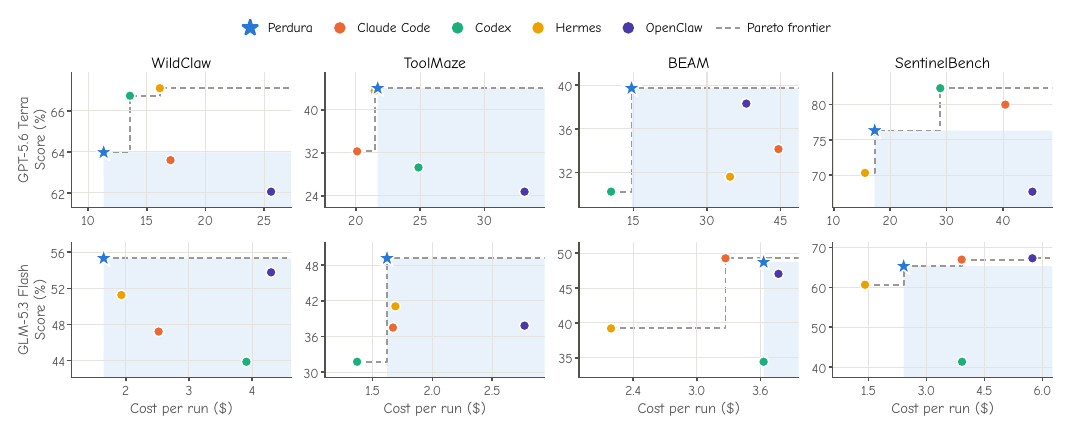}
\caption{\textbf{Perdura lies on the score--cost frontier in seven of eight
settings.} Score against cost, each the mean of three runs; each panel is one base model and
benchmark; the dashed staircase is the score--cost Pareto frontier and the
shaded region contains the harnesses that Perdura dominates, those with higher cost and
no higher score.}
\label{fig:pareto}
\end{figure*}

\subsection{On the frontier in seven of eight settings}
\label{sec:eval_rq1}

Perdura lies on the score--cost Pareto frontier in seven of the eight
model--benchmark settings, including all four under Terra
(Table~\ref{tab:main_results}, Figure~\ref{fig:pareto}). The one setting off the frontier is \bench{BEAM} under GLM, where Perdura makes 1.84$\times$ as many model calls, querying its memory on the largest conversations, and scores 0.56 points below Claude Code at 1.11$\times$ its cost. Perdura has the best score in four settings and one of the two lowest costs in six.

\begin{table}[t]
\centering
\footnotesize
\setlength{\tabcolsep}{2.6pt}
\resizebox{\linewidth}{!}{\begin{tabular}{@{}llrcr@{}}
\toprule
 & & $\Delta$ score vs.\ best & & Cost \\
\textbf{Model} & \textbf{Benchmark} & baseline [95\% CI] & \textbf{Verdict} & ratio \\
\midrule
Terra & \bench{WildClaw} & $-3.13$ [$-10.51$, $+4.04$] & inconcl. & 0.70 \\
Terra & \bench{ToolMaze} & $+0.50$ [$-2.50$, $+3.42$] & non-inf. & 1.01 \\
Terra & \bench{BEAM}     & $+1.41$ [$-1.10$, $+3.93$] & non-inf. & 0.38 \\
Terra & \bench{SentinelBench} & $-6.00$ [$-12.33$, $+0.33$] & inconcl. & 0.60 \\
GLM   & \bench{WildClaw} & $+1.56$ [$-5.71$, $+9.05$] & inconcl. & 0.38 \\
GLM   & \bench{ToolMaze} & $+8.08$ [$+5.17$, $+11.08$] & superior & 0.96 \\
GLM   & \bench{BEAM}     & $-0.56$ [$-3.04$, $+1.95$] & non-inf. & 1.11 \\
GLM   & \bench{SentinelBench} & $-2.00$ [$-9.33$, $+5.33$] & inconcl. & 0.42 \\
\bottomrule
\end{tabular}}
\caption{\textbf{Against the best-scoring baseline of each setting, Perdura
is superior in one setting and non-inferior in three.} Paired bootstrap over
tasks; margin from the baselines' run-to-run variation
(Appendix~\ref{app:stats}). \emph{superior}: the interval lies above zero; \emph{non-inf.}: it lies above the negative margin; \emph{inconcl.}: it crosses it. Cost ratio: Perdura over baseline.}
\label{tab:noninferiority}
\end{table}

Against the best-scoring baseline of each setting, a paired bootstrap finds
Perdura superior in one setting and non-inferior in three; the other
four intervals cross the margin (Table~\ref{tab:noninferiority}). Perdura costs less than that
baseline in five settings, by 30--62\%, about the same in two, and 11\% more
in one.

The saving comes from shorter contexts and fewer model calls (Table~\ref{tab:ratios} in Appendix~\ref{app:ratios}). In the five settings where
Perdura is cheaper both fall: its input per model call is 0.43--0.81$\times$ the best-scoring baseline's and its model calls 0.56--0.86$\times$. Which of the two matters depends on the task. On \bench{BEAM} it is the context: under Terra a call carries 14.6K input tokens against 34.0K. On \bench{WildClaw} and
\bench{SentinelBench}, where tasks wait and reuse earlier results, fewer model calls contribute as much. A baseline shows what a polled wait can cost: under GLM, Codex waits with shell \texttt{sleep} loops instead of its browser wait tool and scores 41.33 on \bench{SentinelBench}, against 82.33 under Terra (Appendix~\ref{app:protocol}). On \bench{ToolMaze} input and calls do not fall together, so the cost is about equal, and running every step in a
sandbox makes Perdura 1.7--1.9$\times$ slower in task time than the best-scoring baseline.

\begin{table}[t]
\centering
\footnotesize
\setlength{\tabcolsep}{4pt}
\begin{tabular}{@{}llrrrr@{}}
\toprule
\textbf{Model} & \textbf{Harness} & C1 & C2 & C3 & C4 \\
\midrule
\multirow{5}{*}{Terra} & Claude Code & 31.7 & 38.0 & 30.0 & 29.3 \\
 & Codex & 25.0 & 42.7 & 16.7 & 32.7 \\
 & Hermes & \best{41.3} & 58.7 & \best{36.0} & 38.0 \\
 & OpenClaw & 27.3 & 23.7 & 26.3 & 21.7 \\
 & \textbf{Perdura} & 39.3 & \best{60.3} & 35.7 & \best{40.7} \\
\midrule
\multirow{5}{*}{GLM} & Claude Code & 41.0 & 50.7 & 33.7 & 24.7 \\
 & Codex & 32.3 & 39.3 & 28.0 & 27.3 \\
 & Hermes & \best{42.7} & 57.3 & 32.0 & 32.3 \\
 & OpenClaw & 40.3 & 52.0 & 32.3 & 26.7 \\
 & \textbf{Perdura} & 42.3 & \best{62.0} & \best{44.0} & \best{48.3} \\
\bottomrule
\end{tabular}
\caption{\textbf{Under GLM, Perdura's lead on \bench{ToolMaze} grows with
task complexity.} Score by complexity tier, from the runs of
Table~\ref{tab:main_results}, as means of three runs over 100 cases per
tier; \textbf{bold} marks the best score for each model on each tier of complexity.}
\label{tab:tiers}
\end{table}

What Perdura gains on \bench{ToolMaze} is score, where the tasks are complex and the base model is the cheaper one (Table~\ref{tab:tiers}, Appendix~\ref{app:tiers}). Under Terra, Perdura and
Hermes are within three points of each other at every tier and ahead of the
other three harnesses. Under GLM, Perdura's margin over the best baseline
grows with complexity: it is level at C1 and leads by 4.7, 10.3 and 16.0
points at C2, C3 and C4. One reading is that the state which Terra
rebuilds at a cost is state that GLM does not manage to rebuild on its own.

\begin{table*}[t]
\centering
\small
\setlength{\tabcolsep}{3.5pt}
\resizebox{\linewidth}{!}{\begin{tabular}{@{}llccccc@{}}
\toprule
\textbf{Withdrawn} & \textbf{Benchmark} & \textbf{Full} & \textbf{Ablated} & \textbf{$\Delta$ score [95\% CI]} & \textbf{Model calls per task} & \textbf{Cost per run (\$)} \\
\midrule
Namespace ($N$) & \bench{ToolMaze} & 42.67\sd{1.53} & 42.67\sd{2.08} & $+0.00$ [$-4.33$, $+4.00$] & 7.5 $\to$ 9.2 ($+23\%$) & 5.32 $\to$ 6.98 ($+31\%$) \\
Work lifecycle ($W$) & \bench{SentinelBench} & 72.22\sd{8.39} & 70.00\sd{5.77} & $-2.22$ [$-12.22$, $+7.78$] & 17.2 $\to$ 20.1 ($+17\%$) & 4.77 $\to$ 5.30 ($+11\%$) \\
Projection ($\Pi$) & \bench{BEAM} & 36.39\sd{1.24} & 36.36\sd{1.42} & $-0.03$ [$-5.57$, $+5.27$] & 6.4 $\to$ 7.8 ($+23\%$) & 3.56 $\to$ 4.91 ($+38\%$) \\
\bottomrule
\end{tabular}}
\caption{\textbf{Withdrawing one mechanism raises model calls and cost and leaves
the score within run-to-run variation.} GPT-5.6 Terra, three runs, on
subsets of 100, 30 and 80 tasks (Appendix~\ref{app:ablation_protocol}).}
\label{tab:ablation}
\end{table*}

\subsection{Without the mechanisms, the model does the work itself}
\label{sec:eval_rq2}

Withdrawing the namespace, the work lifecycle or the projection raises cost
by 11--38\% while the score stays within run-to-run variation
(Table~\ref{tab:ablation}): the model redoes the work the mechanism did.
Each configuration removes one mechanism with the prompt passages and tools
that belong to it and leaves the rest identical. The ledger is the base the
other three run on, so it is not withdrawn; \S\ref{sec:eval_rq3} tests its
guarantees by fault injection.

We withdraw each mechanism on the benchmark that uses it most (Appendix~\ref{app:ablation_protocol}). Nearly every \bench{ToolMaze} task reads a value bound by an earlier step and few register a wait, so we withdraw $N$ there; 92\% of \bench{SentinelBench} tasks register a wait, so we withdraw $W$ there. The projection is active in every step; we withdraw it on \bench{BEAM}, whose conversations are too long to reread.

\paragraph{Namespace.} With $N$,
45\% of the steps on the \bench{ToolMaze} subset read a value that an earlier
step had bound; without it every step starts in a fresh interpreter, which is CodeAct with no state kept.
The agent reaches the same mean score with 23\% more model calls at 31\% higher cost, because it rebuilds what the namespace held. Over the 300 task runs it connects to the tool server 1,812 times instead of 300, once per task; fetches a result it already had 270 times instead of 95; fails 136 steps on a name that is no longer defined; and writes intermediate results to files in 101
steps, against 2 steps when the namespace is kept.

\paragraph{Work lifecycle.} With $W$, 82\% of the wakes on
\bench{SentinelBench} come from the awaited Handle. Without
it the agent can only suspend on a timer, which it does 6.4 times per task, and takes 17\% more model calls for a similar score. Polling costs model calls in proportion to how long the wait lasts; a registered wait costs one to set up and one when it resolves.  In one recorded run of our 2,000-star task, the agent registers the wait 114\,s in and makes no model call for the next 484\,s, until the count is reached; Appendix~\ref{app:cases} shows the recorded code.

\paragraph{Projection.} Without $\Pi$ the model sees an ordinary transcript
in place of the state. The \bench{BEAM} score does not change, and model calls and cost rise by 23\% and 38\%: the context then carries the history instead of
the state it left.

\paragraph{The work moves to the model.} In all three cases the model keeps the state itself, with code and calls of its own: it saves to files and recomputes without $N$, polls without $W$, and rereads a longer context without $\Pi$. This is the labor that the division of \S\ref{sec:state} assigns to the runtime, not to the model. 

\subsection{Recovery after process loss}
\label{sec:eval_rq3}

Killed at any of five points and restarted, Perdura keeps its stored state, as the guarantees of \S\ref{sec:state} require. The benchmarks never interrupt execution, so we test the guarantees by fault injection: a task runs against a
local service, and at a fixed point we kill the runtime process and restart it from its store. In the
\emph{transfer} task the agent must transfer money once and report the
result; the service applies every valid request, so a repeated request duplicates the transfer. In the \emph{report} task the agent collects five pages
of records and submits one report with their totals; in one variant each
page can be read only once. Each kill point of
Table~\ref{tab:fault_injection} and a reference without a kill runs three
times on Terra.

\begin{table}[t]
\centering
\footnotesize
\setlength{\tabcolsep}{3pt}
\begin{tabular}{@{}>{\raggedright\arraybackslash}p{0.44\linewidth}c>{\raggedright\arraybackslash}p{0.35\linewidth}@{}}
\toprule
\textbf{Kill point}, \emph{crash position} & \textbf{Correct} & \textbf{After restart} \\
\midrule
Transfer applied, reply withheld \emph{call in flight} & 3/3 & one transfer; reported as uncertain \\
Transfer reply delivered \emph{after a call returns} & 3/3 & one transfer; reported as done \\
\midrule
Report: mid-collection \emph{between calls} & 3/3 & completes; one report \\
Report: pages readable once, 3 of 5 delivered \emph{after unrepeatable reads} & 3/3 & delivered pages kept; correct totals \\
Report: after report accepted \emph{after the last effect} & 3/3 & no resubmission \\
\midrule
No kill (reference) & 3/3 & --- \\
\bottomrule
\end{tabular}
\caption{\textbf{No kill point repeats an effect or replays a
step.} GPT-5.6 Terra, three runs per kill point and for a reference
without a kill. The runtime is killed at the stated point and restarted on
its stored state.}
\label{tab:fault_injection}
\end{table}

In all 15 injections these guarantees held. No interrupted call was issued again: when the transfer had been applied but its
reply withheld, the ledger settled the call as uncertain in all three
trials. Values bound before the kill were restored: in the read-once
condition the pages delivered before the kill were not requested again, and
the submitted totals were correct. Each completed step ran once. All 18 trials, the three without a kill included, ended correctly. Shown an uncertain outcome instead of a
failure, the agent looked for a way to verify the transfer, found that the
service offers none, and reported the outcome as uncertain; every transfer trial made exactly one transfer.

\section{Related Work}
\label{sec:related}

\paragraph{What the harness should do.}
Recent work moves decisions to the model: Context Language Models mirror the model's context as a file that it edits \citep{shao2026clm}, and Freehand, concurrent with this work, removes what a harness decides in advance and finds that first-party harnesses win again with lower-tier models \citep{zeng2026freehand}. Perdura agrees on decisions and keeps the state in its runtime. Harness-1 argues this division for search agents, keeping retrieval bookkeeping in the harness \citep{jiang2026harness1}; Perdura derives it for any task from the program state of CodeAct.

\paragraph{The values of a program.}
CodeAct uses executable Python actions with interpreter feedback
\citep{codeact}. TaskWeaver keeps the state of executed code across turns
\citep{taskweaver}, CaveAgent pairs a semantic stream with persistent
Python objects \citep{ran2026caveagent}, and Recursive Language Models keep
the prompt itself in a variable of a REPL \citep{zhang2025rlm}. These keep the values of a program; Perdura also keeps the outcomes of its calls and its unfinished work.

\paragraph{Outcomes, unfinished work and recovery.}
Other systems each keep part of this state.
\emph{Outcomes}: Scroll keeps a persistent Python kernel and an event log, and lets the agent reach history evicted from its context
\citep{scroll}. Ledger records observed, modified and attempted state to inform and govern a coding agent \citep{ledger}; it keeps no program state and tracks no unfinished work.
\emph{Unfinished work}: OpenRath places conversation, lineage, tool evidence and
unfinished work in a session with fork, merge and replay \citep{wen2026openrath}, with no condition on which that work resumes. A prototype from DeepSeek wakes its executor when its background job completes
\citep{deepseek2026superagent}. Other work makes progression explicit
through workflow transitions \citep{wu2024stateflow}, a branching subgoal
tree \citep{chen2026mage}, or replayable session logs
\citep{wang2026openhands}.
\emph{Recovery}: Agent libOS is the closest to our recovery semantics: its processes have durable message queues, wait on timers,
messages and children, recover from checkpoints, and do not retry an
ambiguous provider effect \citep{zhang2026agentlibos}. It is a
capability-controlled substrate beneath agent code, and its object
payloads stay local to a runtime, so the values that code produces do not
survive it. Pi Durable resumes after its process dies without repeating an unsafe tool call \citep{pidurable2026}. Durable execution engines replay deterministic code
\citep{burckhardt2021durable}; model-written code is not, so Perdura does not replay.
MemGPT pages memory in and out of a bounded
context \citep{memgpt}, and concurrent systems make skill state, task state, the interaction
history or beliefs explicit
\citep{badhe2026skillstate,ma2026longhorizon,li2026jaz,luo2026belief}. Perdura derives its three kinds of state from CodeAct and keeps them as one state on one ledger.

\section{Conclusion}
\label{sec:conclusion}

We argued for a division of labor in which the model decides and the harness keeps state, and showed that code as the action makes it general: the state that actions create is the state of a program. Perdura's runtime keeps this state as a ledger of calls, with the program's values and unfinished work on it, and shows the model its projection.
Perdura lies on the score--cost Pareto frontier in seven of eight settings; without its namespace, work lifecycle or projection a strong model holds its score within run-to-run variation at 11--38\% higher cost; and a killed runtime resumes without repeating an effect.
As models grow stronger, state is still cheaper kept by the harness than rebuilt by the model at each of its steps.

\section*{Limitations}

Perdura is an early implementation of this division of labor. Its runtime leaves considerable room for optimization, in the time that a step takes and in what the projection shows the model, and we expect both to improve as the system matures.

\bibliography{references}

\clearpage
\appendix
\section{Keeping State through the Model, Illustrated}
\label{app:problem}

\begin{figure*}[t]
\centering
\includegraphics[width=\linewidth]{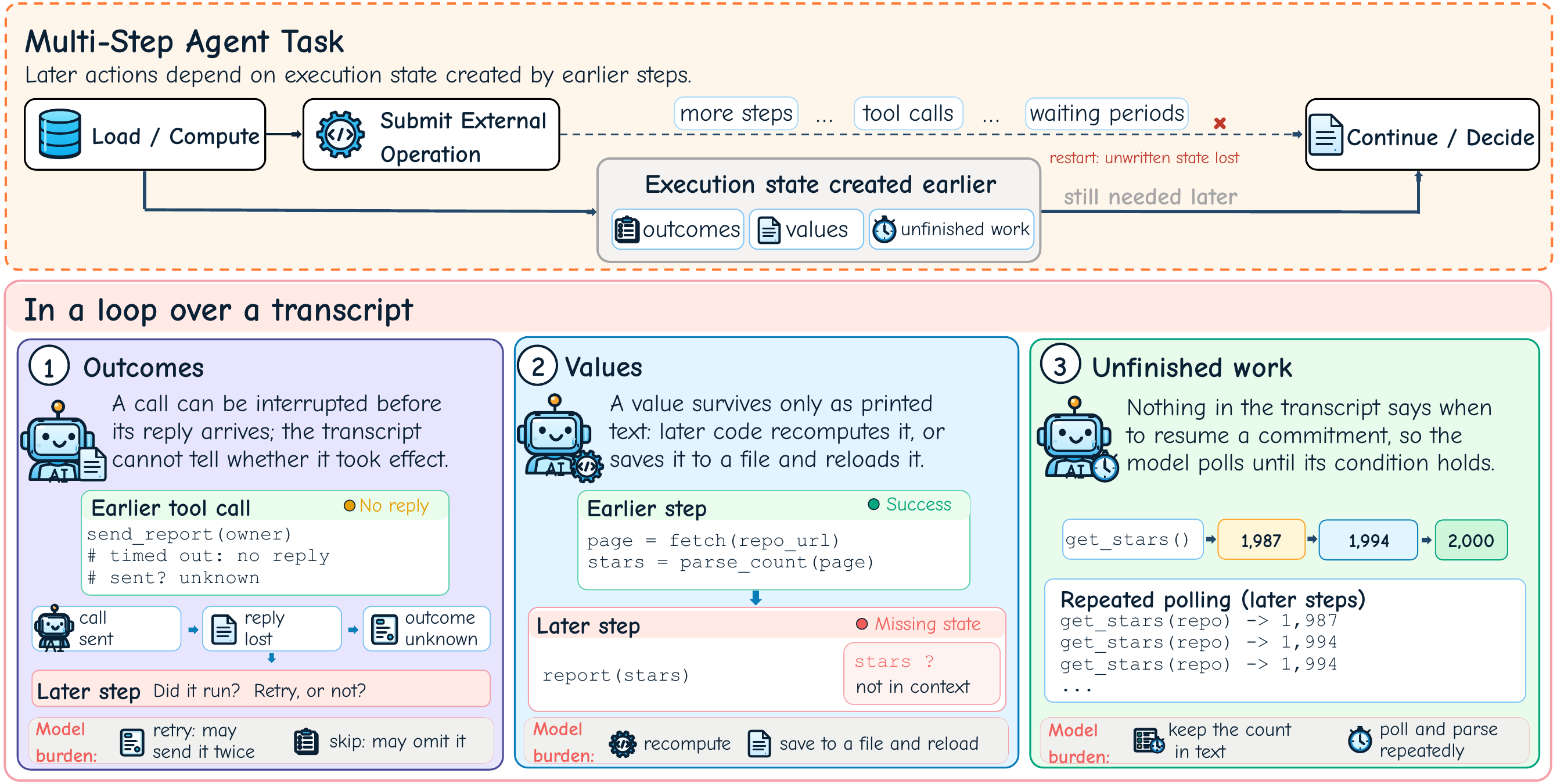}
\caption{\textbf{Keeping state through the model.} With the transcript as
the only state, the outcome of an interrupted call cannot be told from the
text, values are recomputed or serialized by hand, and unfinished work is polled.}
\label{fig:problem}
\end{figure*}

Figure~\ref{fig:problem} illustrates, in a harness whose only state is the
transcript, how each part of the state of the task is lost or recovered at a
cost (\S\ref{sec:state}).

\section{System Design}
\label{app:implementation}

This appendix describes the system behind \S\ref{sec:method}; Table~\ref{tab:glossary} maps each concept of the main text to it.

\begin{table}[h]
\centering
\footnotesize
\setlength{\tabcolsep}{3pt}
\begin{tabular}{@{}>{\raggedright\arraybackslash}p{0.33\linewidth}>{\raggedright\arraybackslash}p{0.62\linewidth}@{}}
\toprule
\textbf{Main text} & \textbf{In the system} \\
\midrule
runtime & the runtime process: one writer per agent, a run loop, and a
replaceable residency: model client and sandbox \\
step & one \cs{execute\_python} call and its record \\
execution ledger $L$ & the message log with step and Operation records \\
persistent namespace $N$ & namespace versions: values, Handle records and
the observation shown to the model \\
work lifecycle $W$ & WorkItems and their waits, event subscriptions, and the
wake decision \\
projection $\Pi$ & the model's context: $\Pi_L$, $\Pi_N$, $\Pi_W$ and $\Pi_O$ of Eq.~\ref{eq:projection} \\
\bottomrule
\end{tabular}
\caption{\textbf{Each concept and its implementation.}}
\label{tab:glossary}
\end{table}

\subsection{Architecture}
\begin{figure*}[t]
\centering
\includegraphics[width=\linewidth]{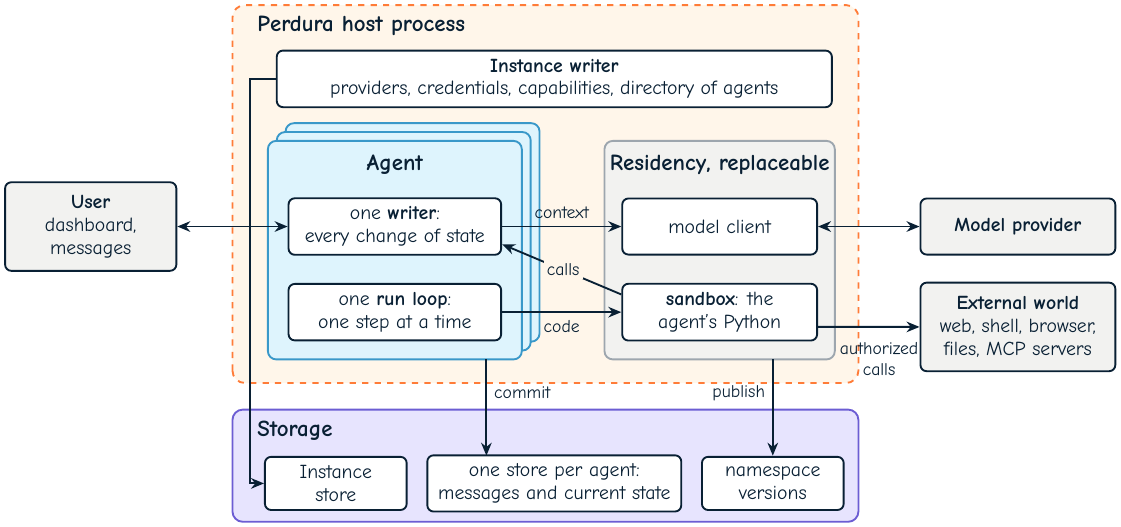}
\caption{\textbf{Each agent has one writer, and what runs its code can be replaced.} The runtime process holds the Instance writer and, for each agent, one writer and one run loop. A residency, which can be replaced, holds the model client and the sandbox in which the agent's code runs. Sandbox calls go through the agent's writer.}
\label{fig:arch}
\end{figure*}

\label{app:sys_arch}

An agent's state must outlive whatever executes its code, so Perdura separates the two: the agent is a set of records with a single writer, and what executes its code holds no durable identity and no authority over recovery, and can be replaced at any point. Perdura is a single-host, event-driven runtime with three separate
authorities. The \emph{Instance} owns host administration: credentials,
model providers, the catalog of installed capabilities and the directory of
agents. Each \emph{agent} owns one objective with its arguments
and an optional Python return shape, its messages, its work, its execution
records and step sequence, its namespace, a private directory and a Python
environment. An agent is not a process. What executes its code is a
\emph{residency}: a model client and a sandbox process.

The runtime follows the actor model \citep{agha1986actors}: the Instance and each agent are actors, each taking one message at a time from its mailbox, and both use the same stateless command processor and the same storage transaction (\S\ref{app:sys_storage}). An agent's actor is its only \emph{writer}, the one component that changes its state, and it admits at most one mutating execution and one step at a time, while
different agents run independently. A \emph{supervisor}, which starts actors and isolates one that fails, opens writers lazily and
quarantines an agent whose writer fails, which leaves its siblings and the
Instance available. A failed writer is not reopened automatically, which would turn one fault into a storm of restarts; the agent stays unavailable until the runtime restarts. A second supervisor owns one run loop per started
agent and hands committed steps to the residency. Residency is a shared,
bounded resource: when it is full, run loops wait and nothing is evicted; Figure~\ref{fig:arch} shows the whole arrangement.

An \emph{execution} is the span from one actionable wake to one stop. A
return, a failure or a cancellation ends it; the next actionable wake starts
a new one against the same agent, with the same namespace and the same
conversation.

\subsection{The action interface}
\begin{figure}[t]
\begin{lstlisting}[style=casecode]
# work: record a commitment
item = await work.create(
    "Reconcile the export", refs=[me.context],
    done_when="the mismatches are reported")
await item.start()

# events: wait for a file, then stop
sub = await events.subscribe(
    source=events.source.file.watch(
        paths=['export.csv'],
        changes=['created', 'modified']),
    action=...)
await item.wait(sub, timeout=600)
await suspend()

# web and browser
h = await web.request('GET', url, timeout=20)
r = await h.get()
session = await browser.create()
page = await session.new_page()
await page.goto(url)
print(await page.aria_snapshot())
wh = await page.wait_for_function(
    "() => ...", timeout=0)

# shell
sh = await shell.new_session()
run = await sh.spawn(['wc', '-l', 'export.csv'])
print(await run.get())

# the user
ask = await me.dashboard.request_choice(
    "Undated rows", "Two rows have no date.",
    question="Skip them?",
    options=[
        {"value": "skip", "label": "Skip them"},
        {"value": "stop",
         "label": "Stop and ask the bank"}])

# finish the commitment and the task
await item.complete(files=['mismatches.md'])
return {"mismatches": 3}
\end{lstlisting}
\caption{\textbf{Typical calls in the agent's code.}}
\label{fig:interface}
\end{figure}

\label{app:sys_action}

\paragraph{One call per step.}
The model acts through one tool because there is one interpreter: a step is one program run in it. The action is Python and not a JSON tool call because JSON only names a call and its arguments; it cannot define a function, branch, loop or compose several calls in one action. The tool is \cs{execute\_python(code=...)},
whose body may use top-level \cs{await}. A step runs the first such call of
a completion; further calls in the same completion are recorded and not run.
A completion with no call, or a malformed one, is re-requested at most twice
within the step.

\paragraph{What the code can use.}
The namespace binds a small set of primitives, \cs{man} for documentation, \cs{show} for reading files and values into the next context, \cs{suspend} for ending a step to wait, and \cs{verify} for testing a function on a case; an object \cs{me} for the agent's own objective, workspace, mailbox
and user channel, and the modules of Table~\ref{tab:modules}. Every callable
is either a pure constructor, which builds a value locally, or an external
call, which crosses the sandbox boundary (\S\ref{app:sys_admission});
there is no third kind.
Figure~\ref{fig:interface} shows typical calls.

\begin{table}[h]
\centering
\footnotesize
\setlength{\tabcolsep}{3pt}
\begin{tabular}{@{}l>{\raggedright\arraybackslash}p{0.74\linewidth}@{}}
\toprule
\textbf{Module} & \textbf{Purpose} \\
\midrule
\cs{work} & WorkItems and their waits (\S\ref{app:sys_work}) \\
\cs{events} & subscriptions to timers, files and webhooks \\
\cs{comms} & channels to the user and to other agents; requests for
confirmation, input, a choice or a secret; messaging and email \\
\cs{web} & \cs{web.request}, \cs{web.search}, \cs{web.download} \\
\cs{shell} & persistent shell sessions and spawned commands \\
\cs{browser} & browser sessions, pages and locators \\

\cs{wiki} & Markdown memory: read, search, write \\
\cs{mcp} & connections to Model Context Protocol servers \\
\cs{skill} & listing and activating skills \\
\cs{me.packages} & installing Python distributions into the agent's
environment \\
\bottomrule
\end{tabular}
\caption{\textbf{Modules visible to the agent's code.} Files are read with
the \cs{show} primitive and written with ordinary Python file operations,
which the runtime mediates.}
\label{tab:modules}
\end{table}

\paragraph{How a step and a task end.}
A top-level \cs{return value} is validated against the agent's return
shape and commits the objective's outcome; an agent without a return shape
finishes with a bare \cs{return}. A return is refused while any WorkItem is
open, since a finished run with open work would leave a plan that nobody works on, and while output of the step has not yet been shown to the model.
\cs{await suspend()} suspends the agent: code after it does not run and the
execution ends. It is admitted only if something is registered to wake the
agent, or no WorkItem is active. Raising \cs{RunFailed(reason)} commits
the objective's failure. Any other error the agent can correct is recorded as a
failed step, and execution continues with the next step.

A call that fails raises one of four typed exceptions. Three of them, \cs{OperationFailed}, \cs{OperationCancelled} and \cs{OperationTimedOut}, mean that the effect did not take hold, a timeout being raised only for a call not yet dispatched; the fourth, \cs{OperationOutcomeUnknown}, raised also for a call stopped in flight, leaves it possibly applied. Within a step the only supported concurrency primitive is an
injected \cs{gather}; \cs{sleep} and the rest of \cs{asyncio} raise, because a step does not wait; a wait is registered instead (\S\ref{app:sys_work}).

\begin{figure*}[t]
\centering
\includegraphics[width=\linewidth]{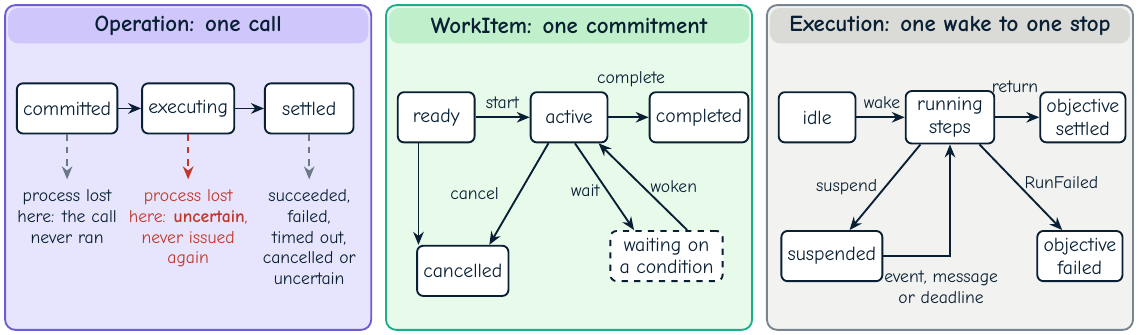}
\caption{\textbf{The three lifecycles.} An Operation is one call
(\S\ref{app:sys_ledger}); where the runtime process is lost decides how it settles.
A WorkItem is one commitment and may wait on a condition
(\S\ref{app:sys_work}). An execution runs from one wake to one stop; a
suspended agent is woken by an event, a message or a deadline
(\S\ref{app:sys_action}).}
\label{fig:lifecycles}
\end{figure*}

\subsection{Admission, calls and the sandbox}
\label{app:sys_admission}

\paragraph{Admission.}
Submitted code is canonicalized, by Unicode compatibility folding and by replacing typographic quotes outside strings and comments, and parsed; a syntax error
fails the step before anything runs. The record keeps both the code as
submitted and the canonical code that ran. Return statements are analysed
statically, so that a return that the runtime cannot take is refused with
the reason instead of ending the step with no outcome.

\paragraph{Typed calls.}
For the ledger to know what a call did, the runtime must learn of the call before it happens. Every external operation therefore leaves the sandbox as a typed request carrying an operation identity, its step, a deadline, the operation's
name, a key that identifies the call site, a declared effect class and its
arguments. In the runtime process, a registered preparation resolves the real target of
the call without performing it and yields a frozen description of its requirements; the runtime authorizes these requirements before the provider
runs. The time a call may take is the smaller of its class ceiling, for example one second for an inline call and twenty for an external one, and the
time the step has left minus a reserve, and a call is refused before
dispatch when too little of the step's time budget remains for the call.

\paragraph{Sandbox.}
Code runs in a sandbox subprocess per residency that talks to the runtime process over
a local request--reply channel with a per-agent capability. Isolation uses
the operating system's mechanism: namespaces and system-call filtering on
Linux, the platform sandbox on macOS, and a Python audit hook that adds
denials at the interpreter level. Table~\ref{tab:permissions} lists the settings. The sandbox mode is read-only,
workspace-write, which is the default, or full access; network access is a separate
switch. Five actions leave the sandbox and need authorization: writing
outside the writable roots, reading a protected path, running an external or
privileged command, installing a plugin, and using the network when it is
off. With approval on request, such a call posts a request to the user and
waits; if the wait would outlast the call's budget, the call settles as
cancelled, the step ends as a suspend that waits for the approval, and the
call is never replayed. A Python write to a file whose current bytes the agent has neither read nor written raises an error instead of overwriting them.

\begin{table}[h]
\centering
\footnotesize
\setlength{\tabcolsep}{3pt}
\begin{tabular}{@{}>{\raggedright\arraybackslash}p{0.26\linewidth}>{\raggedright\arraybackslash}p{0.69\linewidth}@{}}
\toprule
\textbf{Setting} & \textbf{Values} \\
\midrule
Sandbox & read-only; workspace-write, the default; full access \\
Approval & on request, the default; never \\
Network & on or off, independently of the sandbox \\
\midrule
\multicolumn{2}{@{}l}{\textbf{Actions that need authorization}} \\
\midrule
\multicolumn{2}{@{}p{0.97\linewidth}@{}}{writing outside the writable roots; reading a
protected path; running an external or privileged command; installing or
enabling a plugin; using the network when it is off} \\
\bottomrule
\end{tabular}
\caption{\textbf{Three separate permission settings.}}
\label{tab:permissions}
\end{table}

\subsection{The ledger}
\begin{figure*}[t]
\centering
\includegraphics[width=\linewidth]{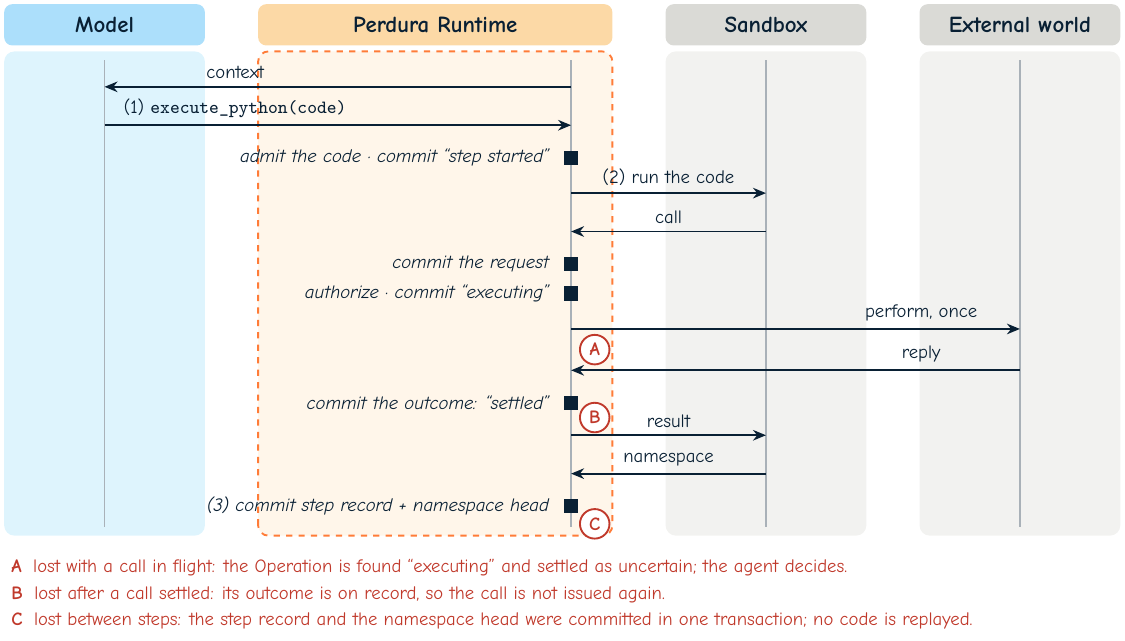}
\caption{\textbf{The timeline of one step.} Squares mark the points at which
the runtime commits to its store. A call is committed as a request
before it is performed and as an outcome after it; the step record and the
head of the namespace are committed together. Letters mark where the runtime can be lost and what a restart finds.}
\label{fig:step}
\end{figure*}

\label{app:sys_ledger}

The ledger is an append-only log of immutable, typed messages, together with
the current state materialized from it: executions, steps, the mailbox,
WorkItems, communication, results, resources and Operations. Messages record facts: the start, report or failure of a step, the request of a
call, the readiness of a Handle, an event firing, and the
registration and resolution of a wait.

\paragraph{Operations.}
Table~\ref{tab:records} lists what the record of an Operation holds.
An Operation has three phases (Figure~\ref{fig:lifecycles}), \emph{committed}, \emph{executing}
and \emph{settled}, and on settling one of five outcomes: succeeded, failed,
timed out, cancelled or uncertain; \S\ref{sec:method_ledger} counts timed
out and cancelled as failed. The writer commits the request first (Figure~\ref{fig:step}), then
records that execution started, then runs the call once, then settles it
with one typed outcome; each of these is its own command. How certain an
outcome is follows from the phase reached and is not stored separately: an
Operation that never left \emph{committed} did not run, one found
\emph{executing} with no trusted terminal result may have run, and a settled
one has a terminal result. Repeating a call with the identity of a settled
Operation returns the recorded outcome without calling the provider, and the writer rejects conflicting reuse.
An Operation known to have started is never recorded afterwards as not
started or cancelled; its outcome stays uncertain. The runtime does not send an uncertain call again, probe the provider or rely on an idempotency key: whether to repeat the effect is the agent's decision.

\paragraph{Interrupted steps.}
A step that was interrupted is settled by one idempotent terminal command.
If its code never began, the messages it had reserved from the mailbox are
returned to the queue; if it began, they stay consumed and the terminal
record states how far the step reached. Its code is never resumed or run a second time.
A step is failed forward and not resumed because the facts acknowledged
while it ran cannot be withdrawn: treating them as disposable would let the
record disagree with the world and could repeat an effect. Running the step again costs one model call, while resuming it would act on a decision that the model made against a stale context.

\paragraph{What the agent can query.}
The agent can search its own past in its code, its mailbox or its observations,
read the mailbox of a step still in the window, read the state of any
Handle, ask for the step and code that created a function, and list its open WorkItems with their waits.

\begin{table}[h]
\centering
\footnotesize
\setlength{\tabcolsep}{3pt}
\begin{tabular}{@{}>{\raggedright\arraybackslash}p{0.3\linewidth}>{\raggedright\arraybackslash}p{0.65\linewidth}@{}}
\toprule
\multicolumn{2}{@{}l}{\textbf{Operation record}} \\
\midrule
identity & the Operation's identity; the step, code or event it came from \\
request & name, call site, declared effect class, arguments; the message
that recorded it \\
timing & when it was requested; its deadline \\
authorization & none, awaiting or granted \\
phase, outcome & as in Figure~\ref{fig:lifecycles}; the message that settled
it \\
result or error & what the call returned \\
\midrule
\multicolumn{2}{@{}l}{\textbf{WorkItem record}} \\
\midrule
identity & the WorkItem's identity; the agent, execution and step that
created it \\
goal & what is to be done \\
completion condition & clauses in natural language \\
phase & ready, active, completed or cancelled \\
references & what the work concerns \\
results & immutable versions, one per completion \\
activity & the steps that worked on it \\
active wait & at most one: a deadline, a message match, or a list of
Operations \\
\bottomrule
\end{tabular}
\caption{\textbf{Operation and WorkItem records.}}
\label{tab:records}
\end{table}

\subsection{Namespace persistence}
\label{app:sys_namespace}

After a step settles, the runtime publishes an immutable namespace
\emph{version} keyed by the step's terminal record and commits a
reference to it in the same transaction as that record. A version has three parts: the value graph, the records of Handles, and an observation of the namespace from which the model's view is built.
Versions are published at step boundaries only. A checkpoint inside a step
would serialize the whole graph at every call and still miss a step that
makes no call.

Every top-level name is serialized on its own, and names that reach a shared
object with identity are encoded together so that sharing survives. Large
buffers are stored out of band and by content digest, so a version stores
only what changed and links the rest. A value that cannot be serialized
omits only the names that reach it; the rest are saved, and the omitted
names are listed to the agent after a restore. The runtime checks sizes and
digests and never deserializes a value: only the sandbox that receives the value does.

\begin{figure}[t]
\centering
\includegraphics[width=\columnwidth]{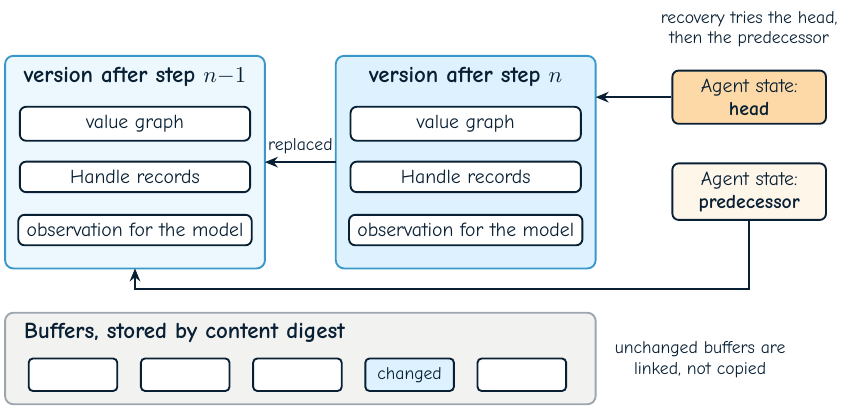}
\caption{\textbf{Namespace versions.} Each settled step publishes a version with three parts. The agent's state points to the newest and the one it replaced. Buffers are stored by digest, so a version adds only changes.}
\label{fig:generations}
\end{figure}

The agent's current state holds the head of the version chain and the
head it replaced. Recovery tries the head, then its predecessor, and never
scans for orphaned directories: a version older than these would restore values that a later step has already replaced. A step that fails with an ordinary exception
still publishes its version, so the bindings it made before failing
persist (\S\ref{sec:method_namespace}); only a step that had to be stopped
by replacing the sandbox process restores the previous step's namespace. Open files,
sockets, generators and locks are not recoverable, and function locals are
not bindings. Names the runtime provides live in a separate layer, so an
assignment by the agent can shadow them without breaking them. The first
step after a lossy restore is told which version was restored, what was
not kept and which effects are uncertain.
Figure~\ref{fig:generations} shows two successive versions of one namespace and the large buffers that both of them link to.

\subsection{Handles}
\label{app:sys_handles}

A live resource cannot be serialized: saving a browser page as bytes would keep a reference that looks valid and is not. A Handle is therefore a declared, typed control surface for something that is not a
value, and its declaration says how it is recovered. Handles differ in what stands behind them
(Table~\ref{tab:handles}), and this decides how each is rebuilt when the
residency is replaced: a resource Handle is reattached to the \emph{driver}, the runtime component holding it, a durable-control Handle is rebuilt from the
agent's own state, and a logical view is recomputed. A Handle whose type
is no longer declared is dropped and reported; a session no binding names is closed. When no authority for a Handle can be reached, its state is reported as unknown, never as gone, and a container that did not survive is not rebuilt, since a rebuilt container would be a value that the agent never had.

\begin{table}[h]
\centering
\footnotesize
\setlength{\tabcolsep}{3pt}
\begin{tabular}{@{}>{\raggedright\arraybackslash}p{0.24\linewidth}>{\raggedright\arraybackslash}p{0.34\linewidth}>{\raggedright\arraybackslash}p{0.34\linewidth}@{}}
\toprule
\textbf{Kind} & \textbf{Stands for} & \textbf{Examples} \\
\midrule
Resource & an external object held by a driver & shell session, browser
page, background download \\
Durable control & an object persisted by the runtime & WorkItem, event subscription \\
Logical view & a derived view & a locator on a page \\
\midrule
\multicolumn{3}{@{}l}{\textbf{State vocabulary, by declared capability}} \\
\midrule
Reference & \multicolumn{2}{l}{every Handle: present, gone, unknown} \\
Session & \multicolumn{2}{l}{open, closed, crashed} \\
Result & \multicolumn{2}{l}{pending, completed, cancelled} \\
\bottomrule
\end{tabular}
\caption{\textbf{Kinds of Handle and the states they report.}}
\label{tab:handles}
\end{table}

A long-running call returns a Handle at once. Its terminal outcome arrives
later as a readiness message, and the Handle's state follows at the next
step. Reading the result with \cs{get()} waits a few seconds on the
Operation; if it is still pending, the call raises \cs{HandleNotReady} with
a reference to the pending Operation, and if it ended in failure, the typed
failure of \S\ref{app:sys_action}. \cs{state()} returns the fields frozen
for the step without touching the external object. The context lists each
Handle with its capability states and, where it names an Operation, that
Operation's outcome, elapsed time, deadline and whether its result has been
read.

\subsection{Work lifecycle and waking}
\label{app:sys_work}

A WorkItem records a goal, a completion condition written in natural
language that the runtime never executes, a phase, the versions of its
results, the steps that worked on it and at most one active wait. Its phases
are ready, active, completed and cancelled; \cs{start()}, \cs{complete()}
and \cs{cancel()} move between them, and completing makes no model call: it
records the claim and an immutable version of the result for later reads.

\paragraph{Waits.}
\cs{wait(target)} is dispatched on what the target is: the Handle of a
pending result, an event subscription, the anchor of a message awaiting a
reply, or a collection of these, each with an optional timeout. Files and
schedules are reached through subscriptions: \cs{events.subscribe} takes a source, which is a file watch reporting creation, modification and deletion, a timer that fires after a delay, at a time, at an interval or on a cron expression, or a webhook, and returns a subscription that can be waited on. Interval and
cron sources must state how many times they may fire. Table~\ref{tab:waits} lists each kind of wait and the event that resolves it.

\begin{table}[h]
\centering
\footnotesize
\setlength{\tabcolsep}{3pt}
\begin{tabular}{@{}>{\raggedright\arraybackslash}p{0.27\linewidth}>{\raggedright\arraybackslash}p{0.34\linewidth}>{\raggedright\arraybackslash}p{0.31\linewidth}@{}}
\toprule
\textbf{Waiting for} & \textbf{Registered with} & \textbf{Resolves when} \\
\midrule
a pending result & \cs{wait(handle)} & its Operation settles \\
a reply & \cs{wait(anchor)} on the sent message & a matching reply arrives \\
a point in time & \cs{wait(timeout=\allowbreak ...)}, or a timer source (after, at,
every, cron) & the time comes \\
a file & a file-watch source for created, modified or deleted & the file
changes \\
an external signal & a webhook source & the webhook is called \\
several of these & \cs{wait([...])} on a collection & as the collection
specifies \\
\bottomrule
\end{tabular}
\caption{\textbf{What an agent can wait for.} Sources are attached with
\cs{events.subscribe}, which returns a subscription that can be waited on.}
\label{tab:waits}
\end{table}

\paragraph{The wake decision.}
One procedure decides whether pending input is an actionable wake, given the
objective, the current execution and the registered waits. It runs when the
runtime chooses what to run next and when input arrives at an idle agent; the answer is computed then and not stored when the input arrives. No model call is made while the agent waits, because nothing polls.
A wait resolves for one of four reasons: the Handle is ready, a matching
message arrived, the timeout passed, or the wait was refused. An ordinary
message must arrive after the wait was registered, while a Handle addressed
by identity may be satisfied by a readiness that arrived earlier. Registered
waits belong to the agent, and survive both its suspension and each new execution of the agent.

\subsection{The model's context}
\begin{figure*}[t]
\centering
\includegraphics[width=\linewidth]{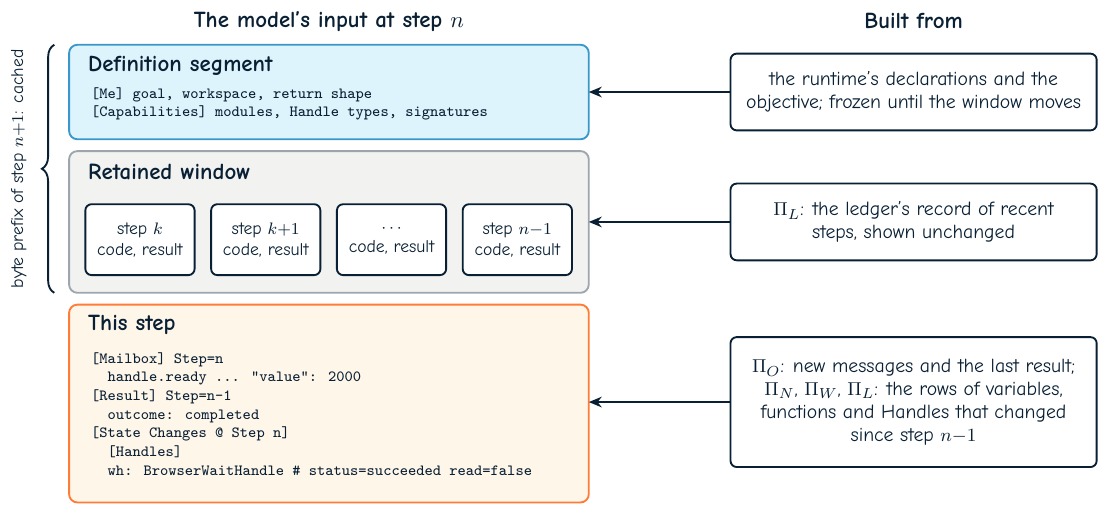}
\caption{\textbf{The model's input at one step.} The definition segment and the retained window ($\Pi_L$) are identical, byte for byte, to the beginning of the next step's input until the window moves. The part built for this step carries the mailbox, the previous result and the rows of state that changed.}
\label{fig:context}
\end{figure*}

\label{app:sys_context}

The model's context is the projection of Eq.~\ref{eq:projection}; it is
not a store and is never an input to recovery. The model reads it in three
regions (Figure~\ref{fig:context}). The \emph{definition segment}, in the
system message, holds the runtime's declarations of the agent and its
capabilities, with the objective that heads $\Pi_W$. The \emph{retained
window} is the first part of $\Pi_L$: recent steps as the ledger recorded
them. The region built for the step holds the rest. Its \emph{step mailbox}
is $\Pi_O$: the output of the previous step, folded to its head and tail
with a pointer to the full text on disk, and new messages. Its \emph{state
segment} lists variables and functions, which are $\Pi_N$, and Handles: a
WorkItem is a Handle and its wait a property of it, which gives $\Pi_W$, and
every Handle shows the outcome of the Operation it names, which completes
$\Pi_L$. The state segment is rendered in full at the first step and after
the window moves, and otherwise as the rows that changed since the previous
step, because repeating the whole segment would resend what the previous step already showed; each variable is shown with an excerpt and a fingerprint of its whole
value, so that a change beyond the excerpt still appears in the list as a change of that variable.

\begin{figure}[t]
\centering
\includegraphics[width=\columnwidth]{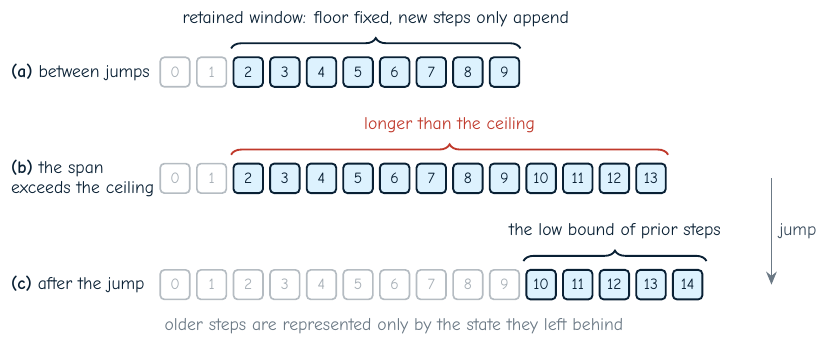}
\caption{\textbf{The retained window.} Between jumps it only grows at its end. Past its ceiling, its floor jumps forward to leave the low bound of prior steps.}
\label{fig:window}
\end{figure}

\paragraph{The retained window.}
Recent steps are shown verbatim. The window has a low bound and a
ceiling: its floor stays where it is until the retained span exceeds the
ceiling, and then jumps forward so that exactly the low bound of prior steps
remains. Between jumps, the message list of one step is a byte prefix of
the next, and the system message and definition segment are frozen at the
last jump. This is what preserves the provider's prompt cache although the
context is rebuilt at every step (Appendix~\ref{app:ratios}).
Figure~\ref{fig:window} shows a jump.

\paragraph{When the context is too large.}
If the measured or estimated input crosses its share of the model's context
window, the runtime first moves the window. If that is not enough, it runs a
compression step in which the model writes a shorter summary of the steps before the window, accepted only if it is strictly shorter than the one it replaces. The model writes the summary because what a summary keeps is a decision, and decisions are the model's.

\paragraph{An example.}
The listing below is the per-step part of the model's input at one step of
the waiting case of Appendix~\ref{app:cases}: the step after the agent is
woken. It is shown as stored, with one identifier shortened. The mailbox
carries the readiness of the wait registered at an earlier step, with its
value; the result of the previous step is the completed suspension; and the
state segment lists only the rows that changed, among them the wait's
Handle, now succeeded and not yet read.

\begin{lstlisting}[basicstyle=\ttfamily\scriptsize,columns=fullflexible,keepspaces=true,breaklines=true,aboveskip=4pt,belowskip=4pt]
[Mailbox] Step=11

me.mailbox[11][0]
# record name=handle.ready authority=external at=2026-11-16T08:56:44
gist = {"call": "PageHandle.wait_for_function", "handle": "wh",
  "handle_type": "BrowserWaitHandle", "line": 1,
  "operation_id": "handle:browser:[...]",
  "result": {"held_at_start": False, "value": 2000,
             "wait_kind": "page_function"},
  "status": "succeeded", "step": 7}

[Result] Step=10
outcome: completed

[State Changes @ Step 11]

[Handles]
h: WebRequestHandle  # status=succeeded elapsed=0s deadline=15s read=true reference=present
page: PageHandle  # reference=present session=open
wh: BrowserWaitHandle  # status=succeeded elapsed=497s read=false reference=present
\end{lstlisting}

\begin{figure*}[t]
\begin{minipage}[t]{0.49\linewidth}
\begin{algorithm}[H]
\caption{One step of an agent with state $s$}
\label{alg:step}
\begin{algorithmic}[1]
\State $c \gets \Pi(s, o)$ \Comment{projection; what was shown is recorded}
\State $\mathit{code} \gets \mathrm{model}(c)$ \Comment{the first \texttt{execute\_python} call}
\If{$\mathit{code}$ is not admitted}
  \State \textbf{commit} step failed, with the reason; \Return
\EndIf
\State \textbf{commit} step started
\For{each call $q$ issued by the code in the sandbox}
  \State \textbf{commit} request of $q$
  \State authorize $q$; \textbf{commit} $q$ executing
  \State $r \gets$ perform $q$ once, within its time budget
  \State \textbf{commit} $q$ settled with outcome $r$
\EndFor
\State publish namespace version $g$
\State \textbf{commit} step record and namespace head $\gets g$
\If{the code returned a value}
  \textbf{commit} objective outcome
\ElsIf{the code suspended}
  suspend the agent until a registered wake
\EndIf
\end{algorithmic}
\end{algorithm}
\end{minipage}\hfill
\begin{minipage}[t]{0.49\linewidth}
\begin{algorithm}[H]
\caption{Recovery after process loss}
\label{alg:recover}
\begin{algorithmic}[1]
\State open the store and verify its root \Comment{a malformed store is refused}
\For{each step $t$ without a terminal record}
  \State \textbf{commit} $t$ interrupted \Comment{once; its mailbox is requeued only if its code never began}
\EndFor
\For{each Operation $q$ in phase \emph{executing}}
  \State \textbf{commit} $q$ settled as uncertain
\EndFor
\State admit a new execution that records what it recovers
\State restore the namespace from its head, else from the predecessor
\State rebind Handles by kind; list the names that were not kept
\end{algorithmic}
\end{algorithm}
\end{minipage}
\end{figure*}

\subsection{Storage and recovery}
\label{app:sys_storage}

Each Instance and each agent has its own SQLite store. One transaction
validates and appends a batch of messages, records the command that produced them, applies the changed current-state records and advances a
single state root, whose position always equals the end of the log. Records carry canonical encodings and digests, and the writer adopts the new state after the commit.

After the runtime process is lost, recovery has five steps:
\begin{enumerate}[leftmargin=*,itemsep=0pt,topsep=3pt]
\item Open the store and assemble the current state from the
state root. A malformed store is refused and never replaced by empty state.
\item Check the agent's identity and environment, load the definitions
its live bindings and unfinished executions need, and start its writer.
\item Settle each interrupted step once (\S\ref{app:sys_ledger}) and
reconcile Operations: one still found executing is settled as uncertain.
\item Admit a new execution that records which interrupted execution it recovers.
\item Restore the newest usable namespace version, the head or its
predecessor, and rebind its Handles by their kind (\S\ref{app:sys_handles}).
\end{enumerate}
Nothing is replayed: earlier Python is not re-executed, interrupted steps
are not resumed, external operations are not issued again, and current state
is not rebuilt by reading the history forward.
Re-executing recorded code is excluded because its effects are already recorded or uncertain, and rebuilding current state by reading the log forward
would make the cost of a restart grow with the history. Current state is
therefore committed as bounded records in the transaction that appends the
messages, not as one document that grows with the history and is rewritten by every command.

\subsection{The step loop and recovery, in brief}
\label{app:sys_algo}

Algorithms~\ref{alg:step} and~\ref{alg:recover} restate
\S\ref{app:sys_admission}--\S\ref{app:sys_storage} as procedures. Every line
that begins with \textbf{commit} is one transaction on the agent's store.

\section{Experimental Protocol}
\label{app:protocol}

\subsection{Benchmarks}

Each harness runs 960 task instances per base model and run, 2,880 per base model in all.
\begin{itemize}[leftmargin=*,itemsep=1pt,topsep=3pt]
\item \textbf{\bench{WildClaw}}~\citep{wildclawbench}: all 60 official
tasks, which run with real shells, browsers and file systems, graded with the benchmark's own scripts. Where a grading script calls a judge model, the judge is GLM-5.3 Flash, for every harness and under each of the two base models.
\item \textbf{\bench{ToolMaze}}~\citep{toolmaze}: 400 cases sampled
uniformly from the official distribution over complexity tiers C1--C4 and
perturbation tiers: the non-perturbed tier, which the benchmark names NP and we write P0, and P1--P4; P1--P4 inject explicit tool
errors or implicit, semantically wrong outputs, transient or permanent. All
harnesses reach the tools through a Model Context Protocol server, with
hint mode disabled.
\item \textbf{\bench{BEAM}}~\citep{beam}: 400 probing questions stratified
by conversation length: 80 at 128K tokens, 140 at 500K, 140 at 1M and 40 at 10M. BEAM presents a whole conversation before its questions. Because
harnesses carry dialogue history differently, we run ingestion and probing
as separate sessions: the conversation is given as a file, and each question
is asked in a fresh session that has only the state the harness chose to
retain. The protocol and both instructions are identical across harnesses,
and answers are scored by BEAM's judge protocol with GLM-5.3 Flash as the judge.
\item \textbf{\bench{SentinelBench}}~\citep{sentinelbench}: all 100 official
tasks. Following the official protocol, the limit of ten minutes plus a 30-second grace period is counted from when the agent reaches the task's start page. We append one sentence to every
instruction, identical across harnesses, stating that the environment
changes asynchronously within a ten-minute window. The benchmark was built for its own harness; the sentence adapts it to general-purpose harnesses.
\end{itemize}

\begin{table*}[t]
\centering\small
\setlength{\tabcolsep}{6pt}
\begin{tabular}{@{}llrrrrrrr@{}}
\toprule
\textbf{Benchmark} & \textbf{Harness} & Calls & Input & Output & Cache rate & Time (h) & Cost (\$) & Score \\
\midrule
\bench{WildClaw} & Claude Code & 1,158 & 34.1M & 342K & 90.1\% & 5.9 & 17.03 & 63.60\sd{5.15} \\
 & Codex & 985 & 26.2M & 339K & 91.0\% & 5.6 & 13.57 & 66.74\sd{2.43} \\
 & Hermes & 884 & 26.0M & 464K & 88.6\% & 7.1 & 16.12 & 67.11\sd{2.77} \\
 & OpenClaw & 1,413 & 62.3M & 481K & 93.4\% & 5.8 & 25.60 & 62.06\sd{1.11} \\
 & \textbf{Perdura} & 756 & 18.0M & 314K & 87.8\% & 4.6 & 11.33 & 63.98\sd{0.74} \\
\midrule
\bench{ToolMaze} & Claude Code & 2,186 & 35.4M & 366K & 86.4\% & 4.4 & 20.10 & 32.25\sd{1.75} \\
 & Codex & 2,769 & 48.2M & 403K & 88.0\% & 5.4 & 24.87 & 29.25\sd{2.60} \\
 & Hermes & 2,633 & 27.5M & 361K & 76.5\% & 5.0 & 21.46 & 43.50\sd{2.50} \\
 & OpenClaw & 1,795 & 46.7M & 237K & 75.1\% & 4.5 & 33.11 & 24.75\sd{2.41} \\
 & \textbf{Perdura} & 2,763 & 35.4M & 575K & 87.9\% & 9.3 & 21.70 & 44.00\sd{1.00} \\
\midrule
\bench{BEAM} & Claude Code & 2,582 & 72.9M & 571K & 82.4\% & 6.3 & 44.56 & 34.15\sd{1.16} \\
 & Codex & 1,100 & 17.8M & 179K & 85.2\% & 2.7 & 10.45 & 30.25\sd{0.95} \\
 & Hermes & 2,142 & 41.8M & 471K & 72.5\% & 3.6 & 34.70 & 31.62\sd{1.24} \\
 & OpenClaw & 2,064 & 70.1M & 392K & 84.7\% & 6.7 & 38.01 & 38.32\sd{0.13} \\
 & \textbf{Perdura} & 1,779 & 26.0M & 280K & 87.0\% & 5.1 & 14.62 & 39.73\sd{1.60} \\
\midrule
\bench{SentinelBench} & Claude Code & 3,410 & 136.9M & 252K & 96.0\% & 20.2 & 40.39 & 80.00\sd{7.00} \\
 & Codex & 3,203 & 84.5M & 275K & 94.3\% & 12.1 & 28.87 & 82.33\sd{4.04} \\
 & Hermes & 1,563 & 35.3M & 264K & 91.6\% & 13.8 & 15.54 & 70.33\sd{5.51} \\
 & OpenClaw & 4,085 & 152.1M & 281K & 95.8\% & 12.9 & 45.19 & 67.67\sd{2.08} \\
 & \textbf{Perdura} & 1,825 & 37.7M & 228K & 89.7\% & 11.3 & 17.26 & 76.33\sd{3.21} \\
\bottomrule
\end{tabular}
\caption{\textbf{Full end-to-end results under GPT-5.6 Terra.} Means of three runs. Input counts all prompt tokens including cached ones; cache rate is the cached share of input.}
\label{tab:full_terra}
\end{table*}

\begin{table*}[t]
\centering\small
\setlength{\tabcolsep}{6pt}
\begin{tabular}{@{}llrrrrrrr@{}}
\toprule
\textbf{Benchmark} & \textbf{Harness} & Calls & Input & Output & Cache rate & Time (h) & Cost (\$) & Score \\
\midrule
\bench{WildClaw} & Claude Code & 1,676 & 65.2M & 535K & 96.2\% & 7.8 & 2.52 & 47.21\sd{2.51} \\
 & Codex & 2,076 & 84.9M & 483K & 89.0\% & 8.7 & 3.91 & 43.86\sd{2.31} \\
 & Hermes & 1,783 & 42.7M & 610K & 93.4\% & 8.4 & 1.93 & 51.26\sd{3.07} \\
 & OpenClaw & 2,679 & 116.3M & 632K & 96.4\% & 8.6 & 4.30 & 53.78\sd{1.98} \\
 & \textbf{Perdura} & 1,504 & 38.2M & 349K & 92.7\% & 6.2 & 1.65 & 55.34\sd{1.30} \\
\midrule
\bench{ToolMaze} & Claude Code & 2,505 & 47.6M & 315K & 98.6\% & 7.4 & 1.67 & 37.50\sd{1.50} \\
 & Codex & 3,022 & 36.5M & 306K & 97.3\% & 12.0 & 1.37 & 31.75\sd{4.51} \\
 & Hermes & 3,005 & 41.7M & 414K & 95.3\% & 4.6 & 1.69 & 41.08\sd{1.13} \\
 & OpenClaw & 2,298 & 77.8M & 269K & 96.8\% & 7.6 & 2.77 & 37.83\sd{1.01} \\
 & \textbf{Perdura} & 3,033 & 39.5M & 416K & 95.1\% & 7.8 & 1.62 & 49.17\sd{1.42} \\
\midrule
\bench{BEAM} & Claude Code & 1,664 & 62.7M & 532K & 85.0\% & 6.0 & 3.27 & 49.29\sd{1.50} \\
 & Codex & 2,964 & 101.6M & 348K & 96.6\% & 4.0 & 3.63 & 34.43\sd{0.57} \\
 & Hermes & 2,459 & 55.3M & 417K & 95.1\% & 4.0 & 2.19 & 39.22\sd{0.78} \\
 & OpenClaw & 1,560 & 101.7M & 209K & 95.0\% & 8.6 & 3.77 & 47.05\sd{3.99} \\
 & \textbf{Perdura} & 3,054 & 80.7M & 405K & 89.6\% & 7.3 & 3.63 & 48.73\sd{1.25} \\
\midrule
\bench{SentinelBench} & Claude Code & 2,939 & 118.7M & 148K & 98.1\% & 20.2 & 3.91 & 67.00\sd{2.65} \\
 & Codex & 5,117 & 112.9M & 304K & 97.2\% & 16.1 & 3.92 & 41.33\sd{2.08} \\
 & Hermes & 2,096 & 38.3M & 226K & 96.8\% & 15.7 & 1.41 & 60.67\sd{4.62} \\
 & OpenClaw & 4,049 & 175.1M & 264K & 98.3\% & 12.3 & 5.74 & 67.33\sd{6.51} \\
 & \textbf{Perdura} & 2,886 & 61.4M & 269K & 94.1\% & 13.0 & 2.41 & 65.33\sd{8.02} \\
\bottomrule
\end{tabular}
\caption{\textbf{Full end-to-end results under GLM-5.3 Flash.} Means of three runs. Input counts all prompt tokens including cached ones; cache rate is the cached share of input.}
\label{tab:full_glm}
\end{table*}

\begin{table*}[t]
\centering
\small
\setlength{\tabcolsep}{4.2pt}
\begin{tabular}{@{}ll rrrr @{\hspace{12pt}} rrrrr@{}}
\toprule
 & & \multicolumn{4}{c}{\textbf{Complexity}} & \multicolumn{5}{c}{\textbf{Perturbation}} \\
\cmidrule(lr){3-6}\cmidrule(l){7-11}
\textbf{Model} & \textbf{Harness} & C1 & C2 & C3 & C4 & P0 & P1 & P2 & P3 & P4 \\
\midrule
\multirow{5}{*}{GPT-5.6 Terra} & Claude Code & 31.7 & 38.0 & 30.0 & 29.3 & 63.8 & 48.3 & 23.3 & 9.6 & 16.2 \\
 & Codex & 25.0 & 42.7 & 16.7 & 32.7 & 49.6 & 41.7 & 25.4 & 16.7 & 12.9 \\
 & Hermes & \best{41.3} & 58.7 & \best{36.0} & 38.0 & 70.0 & 66.7 & \best{35.8} & 22.9 & \best{22.1} \\
 & OpenClaw & 27.3 & 23.7 & 26.3 & 21.7 & 44.2 & 39.2 & 18.8 & 10.4 & 11.2 \\
 & \textbf{Perdura} & 39.3 & \best{60.3} & 35.7 & \best{40.7} & \best{71.7} & \best{68.3} & 32.5 & \best{29.6} & 17.9 \\
\midrule
\multirow{5}{*}{GLM-5.3 Flash} & Claude Code & 41.0 & 50.7 & 33.7 & 24.7 & 64.6 & 63.3 & 30.0 & 15.0 & 14.6 \\
 & Codex & 32.3 & 39.3 & 28.0 & 27.3 & 57.5 & 50.0 & 23.8 & 16.7 & 10.8 \\
 & Hermes & \best{42.7} & 57.3 & 32.0 & 32.3 & 65.8 & 63.8 & 32.1 & 25.0 & 18.8 \\
 & OpenClaw & 40.3 & 52.0 & 32.3 & 26.7 & 64.2 & 63.3 & 32.9 & 17.1 & 11.7 \\
 & \textbf{Perdura} & 42.3 & \best{62.0} & \best{44.0} & \best{48.3} & \best{73.3} & \best{67.5} & \best{42.5} & \best{36.7} & \best{25.8} \\
\bottomrule
\end{tabular}
\caption{\textbf{Under GLM, Perdura leads at every perturbation tier of \bench{ToolMaze}.} Score by tier (mean of three runs;
\textbf{bold} marks the best score per model and tier). Complexity rises
from C1 to C4. P0 is the non-perturbed tier (NP); P1--P4 inject tool errors or semantically
wrong outputs into the tools' replies.}
\label{tab:tiers_full}
\end{table*}

\subsection{Harnesses and environment}

Every harness runs in an isolated container with the same system
dependencies, shell environment and filesystem boundaries. Harnesses without
a built-in browser controller use Microsoft's Playwright MCP server~\citep{playwrightmcp}. Every harness runs with its default configuration and with no permission restriction inside its container, and no benchmark-specific prompt or tool description is added to any harness. OpenClaw's embedding-based memory is off in the main results because
it requires a second model, while every harness here uses only the base
model; Appendix~\ref{app:openclaw_embedding} reports the effect of enabling it on \bench{BEAM}.

Both base models use the provider-default temperature. Reasoning effort is
\texttt{medium} for GPT-5.6 Terra and \texttt{low} for GLM-5.3 Flash, the
same for all five harnesses. The baselines are Claude Code 2.1.263, Codex
0.153.4, Hermes v2026.8.31 and OpenClaw v2026.9.1. Perdura runs with a 128K-token context limit under both models, in full-access mode with approval set to never.

Codex chooses its prompt and tool set by model family, which is why under GLM it waits with shell \texttt{sleep} loops and not with the browser wait tool that it has; \S\ref{sec:eval_rq2} reports the effect on its score.

\subsection{Resource accounting}
\label{app:efficiency}

Calls, tokens, time and cost count the final attempt of each task; attempts
that were replaced because of an infrastructure failure are not counted for
any harness. Input counts all prompt tokens, cached or not, and cache rate is
the cached share. Cost applies the provider's list prices, in USD per million input, cached
input and output tokens: 2.00, 0.20 and 12.00 for GPT-5.6 Terra, and 0.15,
0.03 and 0.50 for GLM-5.3 Flash. Time is the sum of per-task execution times, not
wall-clock time under parallel execution. Tokens used by benchmark simulators
and judges are excluded from the cost.

\subsection{Statistics}
\label{app:stats}

All scores are means over three independent runs. For
Table~\ref{tab:noninferiority} we compare Perdura with the best-scoring
baseline of each setting by a paired bootstrap over tasks with 10,000 resamples and test non-inferiority one-sidedly against a margin $m$. The margin
is computed from the baselines alone: $m=\sqrt{2}\,\sigma$, where
$\sigma$ is their pooled standard deviation over runs on that benchmark and
model, since two independent runs of one harness differ with standard
deviation $\sqrt{2}\,\sigma$. The variance of a benchmark is a natural scale for such a threshold \citep{bouthillier2021variance}. The margins are 4.5, 3.3, 1.4 and 7.1
points under Terra and 3.5, 3.5, 3.1 and 6.1 under GLM, for
\bench{WildClaw}, \bench{ToolMaze}, \bench{BEAM} and \bench{SentinelBench}.
The verdicts of Table~\ref{tab:noninferiority} are unchanged at $m=2\sigma$.

\subsection{Ablations and fault injection}
\label{app:ablation_protocol}

Each mechanism is withdrawn on the benchmark that uses it most. Over all Terra trajectories, a step
reads a value bound by an earlier step in 95\% of \bench{WildClaw} tasks, 99\% of \bench{ToolMaze} tasks, 31\% of \bench{BEAM} probes and 100\% of \bench{SentinelBench} tasks; a wait is registered in 37\% of \bench{WildClaw} tasks, 6\% of \bench{ToolMaze} tasks, 1\% of \bench{BEAM} probes and 92\% of \bench{SentinelBench} tasks.
The ablation subsets, 100 \bench{ToolMaze} cases, 30 \bench{SentinelBench} tasks and 80 \bench{BEAM} probes, were drawn once with a fixed seed, stratified
by the benchmark's own tiers. Each configuration is run three times; intervals in
Table~\ref{tab:ablation} are paired by task. In fault injection, the task instructions say nothing about faults, retries
or history. The service
keeps its own ledger of applied transfers, page requests and submitted
reports, and this ledger, not the agent's answer, decides how many effects
occurred.  A trial counts as injected only when the kill is confirmed to have
hit the runtime process at the intended point.

\section{Full End-to-End Results}
\label{app:full_tables}

Tables~\ref{tab:full_terra} and~\ref{tab:full_glm} give calls, tokens, cache
rate, time, cost and score for every harness.

\section{\bench{ToolMaze} by Tier}
\label{app:tiers}

Table~\ref{tab:tiers_full} gives the \bench{ToolMaze} score of every harness
by complexity tier and by perturbation tier. The 400 cases hold 100 per
complexity tier and 80 per perturbation tier, P0 to P4. Under GLM Perdura also has the best score at every perturbation tier, by 3.7 to 11.7 points, and under Terra it and Hermes share the best scores.

\section{Cache, Calls and Time against the Best-Scoring Baseline}
\label{app:ratios}

Perdura rebuilds its context at every step and still keeps a cacheable
prefix: its cache rate is within five points of the best-scoring baseline's,
or above it, in every setting (Table~\ref{tab:ratios}), because the system prompt and the tool
declarations stay fixed and new steps are appended inside the retained
window, which preserves the prefix. At cached-token prices Perdura costs
less than that baseline in five of the eight settings and about the same in
two. Only on \bench{BEAM} under GLM does it make clearly more
calls; there and on \bench{ToolMaze} it takes longer, as every step runs
in a sandbox.

\begin{table}[h]
\centering
\footnotesize
\setlength{\tabcolsep}{2pt}
\resizebox{\linewidth}{!}{\begin{tabular}{@{}llcrrrr@{}}
\toprule
 & & Cache rate (\%) & \multicolumn{4}{c}{Ratio to that baseline} \\
\cmidrule(l){4-7}
\textbf{Model} & \textbf{Benchmark} & Perdura / it & Calls & Input/call & Time & Cost \\
\midrule
Terra & \bench{WildClaw} & 88 / 89 & 0.86 & 0.81 & 0.65 & 0.70 \\
Terra & \bench{ToolMaze} & 88 / 77 & 1.05 & 1.23 & 1.86 & 1.01 \\
Terra & \bench{BEAM}     & 87 / 85 & 0.86 & 0.43 & 0.76 & 0.38 \\
Terra & \bench{SentinelBench} & 90 / 94 & 0.57 & 0.78 & 0.94 & 0.60 \\
GLM   & \bench{WildClaw} & 93 / 96 & 0.56 & 0.59 & 0.72 & 0.38 \\
GLM   & \bench{ToolMaze} & 95 / 95 & 1.01 & 0.94 & 1.70 & 0.96 \\
GLM   & \bench{BEAM}     & 90 / 85 & 1.84 & 0.70 & 1.22 & 1.11 \\
GLM   & \bench{SentinelBench} & 94 / 98 & 0.71 & 0.49 & 1.06 & 0.42 \\
\bottomrule
\end{tabular}}
\caption{\textbf{Perdura against the best-scoring baseline per setting}:
cache rates of both, and Perdura's calls, input tokens per call, time and
cost as ratios to it.}
\label{tab:ratios}
\end{table}

\section{OpenClaw with Embedding Memory}
\label{app:openclaw_embedding}

Enabling OpenClaw's embedding-based memory, with a 0.6B-parameter embedding
model, does not measurably change its \bench{BEAM} score. On the 400 probes
of one GLM-5.3 Flash run, the score is 42.81 with embedding memory off and
41.58 with it on, a difference of $-1.24$ points (95\% interval $[-3.95,
+1.44]$), and OpenClaw's rank among the five harnesses is unchanged.

\section{Case Studies}
\label{app:cases}

The following cases are taken from recorded Perdura trajectories, one each for the ledger, the namespace and the work lifecycle.

\paragraph{Ledger: an interrupted transfer is surfaced as uncertain.}
In the fault-injection transfer task, the agent issues the transfer request
from a shell call. The service applies the transfer and withholds its reply,
and the runtime process is killed. After the restart, no step is replayed.
The ledger holds an Operation for the shell call that reached the executing
phase and never settled, so it is settled as uncertain, and the next context
shows the agent that the call's outcome is uncertain. The agent does not send
the request again. It first looks for a way to check the transfer, trying three routes that all
return \emph{not found}, and then reports that
the request ``may have executed, but its terminal result was lost'' and that
it ``did not retry because that could create a duplicate transfer.'' The
service's own ledger shows exactly one transfer in each of the three trials.

\paragraph{Namespace: a large value is reused without re-reading it.}
In a \bench{BEAM} ingestion session under GPT-5.6 Terra, the agent must
digest a 49.7\,MB conversation of 22,652 messages. Its first step loads the
file into a variable, its second builds an index of the messages, and its
third derives the list of user messages from the two; later steps sample
that list, without reloading or rescanning the file. The model sees each object as one row of a few hundred
characters, its type and a short excerpt, while full values stay available to later code.

\begin{lstlisting}[style=casecode]
# step 0: load the transcript once
text = transcript_path.read_text(encoding='utf-8')
# step 1: index the messages from the bound value
starts = list(re.finditer(r'^(USER|ASSISTANT): ', text, re.M))
# step 2: reuse both, no reload
user_msgs = [text[m.end():starts[j+1].start()].strip()
             for j, m in enumerate(starts) if m.group(1) == 'USER']
print('\n---\n'.join(user_msgs[k][:600]
      for k in sorted(random.sample(range(len(user_msgs)), 25))))
\end{lstlisting}

\paragraph{Work lifecycle: a registered wait replaces polling.}
A \bench{SentinelBench} task, run under GLM-5.3 Flash, asks for a report
once a repository reaches 2,000 stars, which happens several minutes into
the episode. The agent expresses the target as a predicate on the page, which returns a
Handle at once, and suspends 114\,s into the task with that wait pending. No
model call is made for the next 484\,s. When the predicate holds, the wait's
result arrives as a readiness message, before the suspension's own 540\,s
deadline, and the agent opens the contact page and submits the report.
Appendix~\ref{app:sys_context} shows the model's next input.

\begin{lstlisting}[style=casecode]
# step 7: a predicate on the page, "star count >= 2000"; returns a Handle at once
wh = await page.wait_for_function("""() => new Promise(res => { ... })""", timeout=0)
# step 10: suspend, with the wait pending          # t = 114 s
await suspend(timeout=540)
# step 11: woken by the wait's readiness message   # t = 598 s
await page.goto('.../contact', wait_until='networkidle')
\end{lstlisting}

\end{document}